\documentclass[11pt,a4paper]{article}
\usepackage[left=25mm,right=25mm,top=23mm,bottom=25mm]{geometry}
\usepackage[T1]{fontenc}
\usepackage[utf8]{inputenc}
\usepackage{mathptmx}
\usepackage{courier}
\usepackage{xcolor}
\usepackage{titlesec}
\usepackage{fancyhdr}
\usepackage{titling}
\titleformat{\section}{\large\bfseries}{\thesection}{0.65em}{}
\titleformat{\subsection}{\normalsize\bfseries}{\thesubsection}{0.65em}{}
\titlespacing*{\section}{0pt}{16pt}{7pt}
\titlespacing*{\subsection}{0pt}{12pt}{5pt}
\titlespacing*{\paragraph}{0pt}{8pt}{0.6em}
\pretitle{\begin{center}\LARGE\bfseries}
\posttitle{\par\end{center}\vskip 0.45em}
\preauthor{\begin{center}\normalsize}
\postauthor{\par\end{center}}
\predate{}
\postdate{}
\usepackage{microtype}
\usepackage{graphicx}
\usepackage{caption}
\usepackage{longtable,booktabs,array}
\usepackage{amsmath}
\usepackage{enumitem}
\usepackage[numbers,sort&compress]{natbib}
\usepackage{xurl}
\usepackage[colorlinks=true,citecolor=blue!55!black,urlcolor=blue!55!black,linkcolor=blue!55!black]{hyperref}

\setlist[itemize]{leftmargin=*,itemsep=3pt,topsep=3pt}
\newcommand{\tianmu}{TianMu-Video}

\usepackage{amssymb,tabularx,placeins}
\newcolumntype{Y}{>{\raggedright\arraybackslash}X}
\hypersetup{
  pdftitle={TianMu-Video: Advancing the Quality--Cost Pareto Frontier in E-Commerce Video Generation},
  pdfauthor={TianMu Team}
}
\title{\tianmu: Advancing the Quality--Cost Pareto Frontier\\in E-Commerce Video Generation}
\author{TianMu Team}
\date{}

\newcommand*{\HuggingFaceURL}{https://huggingface.co/TianmuResearch/Tianmu-Video-LTX-2-5}
\newcommand*{\GitHubURL}{https://github.com/TianmuResearch/Tianmu-Video-Agent}
\postauthor{%
  \vadjust{\vbox to 0pt{\kern 7pt
    \hbox to \linewidth{\hfil\small
      \href{\HuggingFaceURL}{%
        \raisebox{-2.6pt}{\includegraphics[height=12pt]{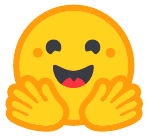}}%
        \hspace{0.35em}Hugging Face}%
      \hspace{1.5em}%
      \href{\GitHubURL}{%
        \raisebox{-2.1pt}{\includegraphics[height=10.8pt]{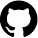}}%
        \hspace{0.35em}GitHub}%
      \hfil}%
    \vss}}%
  \par\end{center}}

\begin{document}
\maketitle\thispagestyle{plain}
\begin{abstract}
Scalable e-commerce video generation requires product fidelity, faithful demonstrations, and accurate selling-point communication at sustainable cost. We present TianMu-Video, a framework combining model-aware agent design with domain post-training. Production configurations pair native multi-shot or image-assisted shot-by-shot generation with fixed workflows or adaptive execution. For LTX and H3, post-training combines supervised fine-tuning, preference and reward optimization, and few-step distillation using curated livestream footage and scenario-driven synthetic data. Human evaluation on matched production requests found 91.8\% of TianMu-Video outputs usable, compared with 95.0\% for Seedance 2.0, while its mean end-to-end cost per 20-second video was approximately 1/155 as high. In a separate blinded comparison under matched generation conditions, reviewers preferred the final post-trained generator over its base checkpoint in 76.4\% of the 263 pairs with a decisive preference. This technical report documents the production strategies, training practices, and evaluation methodology underlying this quality--cost trade-off.
\end{abstract}
\section{Introduction}
\label{sec:introduction}
Video has become a cornerstone of modern e-commerce, driving demand for content across diverse products and creative requirements. Breakthroughs in visual fidelity, motion generation, and reference conditioning are enabling video generation models to fundamentally reshape how such content is produced. Proprietary video generation services such as HappyHorse, Kling, and Seedance offer commercially accessible generation capabilities~\cite{happyhorse,kling,seedance2}, while open-weight families such as HunyuanVideo, Wan, LTX, and MiniMax H3 provide foundations for application-specific adaptation and deployment~\cite{hunyuan,wan,ltx,h3}. However, visual appeal alone is insufficient: a useful e-commerce video must preserve product identity, complete the requested demonstration, and communicate the intended selling points accurately. These requirements motivate product-centric generation and evaluation~\cite{evbench,adspark,boreal,anchorcrafter,dreamactorh1,homa}.

Deploying these capabilities at scale introduces an economic constraint. Merchants and platforms need a continuing supply of videos across products, creative formats, and delivery contexts, while sustainable deployment depends on return on investment (ROI). The cost of producing and revising each usable video therefore determines how much content can be created and tested within a fixed budget. This report asks whether comparable or better video quality can be delivered at a lower end-to-end production cost, enabling broader creative testing and deployment.

\begin{figure}[!htbp]
\centering
\includegraphics[width=\linewidth]{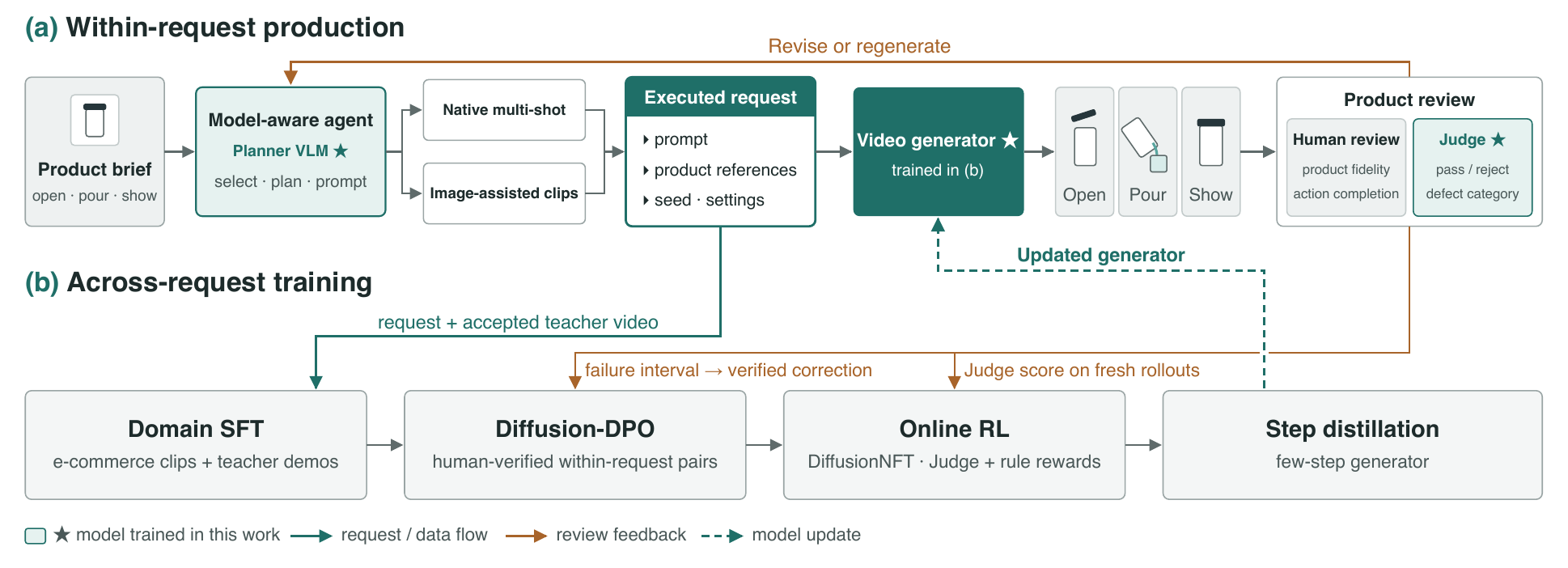}
\caption{TianMu-Video overview. (a) Within a request, the model-aware agent selects a generation strategy and issues an executed request (prompt + references) to the generator; product review checks product fidelity and action completion and can trigger revision or regeneration (brown). (b) Across requests, executed requests and review outcomes supervise the generator: livestream clips and teacher demonstrations for domain SFT, human-verified correction pairs for Diffusion-DPO, and TianMu-Video-Judge--scored rollouts for online RL, followed by four-step distillation. Example brief: travel tumbler (open, pour, show).}
\label{fig:frontier-evidence}
\end{figure}

We consider a production request consisting of verified product information, reference assets, and video production requirements specifying the intended content and delivery constraints. Its output may be a single product shot or a multi-shot video with narration and on-screen text. This setting presents three coupled challenges. 

\textbf{First, quality is conjunctive.} Product fidelity, requested action completion, temporal coherence, and applicable audio-visual requirements must hold together. Attractive lighting cannot compensate for an incorrect product, and a static presentation cannot substitute for a required manipulation. Generic perceptual or text-alignment scores are useful diagnostics, but they do not alone determine whether an asset meets its video production requirements.

\textbf{Second, production requests and generator capabilities are mismatched.} E-commerce video production requirements combine heterogeneous operations, including material selection, product presentation, human motion, hand--object interaction, camera control, and spoken explanation. Their difficulty depends on the available references and the generator's capabilities. A plan that is fluent in language may be unreliable when rendered. Conversely, some presentation goals can be satisfied by preserving a reference image and applying programmatic camera motion, without synthesizing a new product appearance. Planning must therefore account for execution constraints while satisfying the original video production requirements.

\textbf{Third, the relevant cost extends beyond a denoising pass.} Preparation, planning, generation, assessment, revision, and discarded outputs all consume resources. More parallel hardware can reduce latency without proportionally reducing resource consumption. Consequently, generator speed, service price, and the cost of delivering an acceptable video are different quantities. A useful evaluation must make these accounting boundaries explicit.

Existing research offers complementary solutions. Domain-specific data and post-training improve product-centric generation~\cite{adspark,boreal}. LLM-guided systems organize scenes and references~\cite{videodirector,videostudio}, capability-aware agents select execution tools~\cite{spagent}, and feedback-driven methods refine plans or generated outputs~\cite{videoagent,vista}. More recent work learns agent policies with frozen generators or jointly optimizes a planner and video executor~\cite{mvagent,tempact}. Distillation reduces sampling effort~\cite{progressive,dmd2,rcm}, and multidimensional benchmarks improve quality measurement~\cite{vbench,vbenchpp,evalcrafter}. This report studies how to coordinate planning, domain adaptation, and inference acceleration to improve the quality--cost trade-off in e-commerce video generation.

We present \tianmu, an efficient e-commerce video generation system that combines domain-specific post-training, capability-aware planning, and efficient inference. The system is designed to improve product fidelity and task completion while reducing the end-to-end cost of producing acceptable videos. On the planning side, product understanding, material selection, shot construction, and failure-informed revisions produce executable generation requests. Reference-preserving operations and generative synthesis are selected according to the required visual evidence; an alternative production route is valid only if it satisfies the same video production requirements. On the model side, processed livestream replays teach presenter-led product demonstration and explanation. Complementary synthetic data are generated by stronger models from task prompts constructed by format-specific skills and agents. SFT, RL, and few-step distillation then target domain capability, output quality, and sampling cost, respectively.

Image generation and editing can provide an intermediate stage between shot planning and video synthesis: the agent constructs product-grounded first frames and shared visual references, then uses them to condition the video generator. This route builds on reference-conditioned generation and image editing~\cite{dreambooth,ipadapter,qwenimage,seedream4,kontext}. Its role is to establish composition and product appearance before motion is generated; its contribution is measured by final-video human preference, usability, and total production cost.

Product-grounded assessment connects execution to improvement at two timescales. Within a production request, feedback guides revisions to the shot plan, reference assets, or generation settings. Across requests, recurring failures inform data selection and subsequent domain post-training. This separation makes the roles of agent adaptation and model improvement explicit and allows their contributions to be tested independently.

We evaluate TianMu-Video through system-level and checkpoint-level comparisons. On matched production requests, human reviewers rated 91.8\% of TianMu-Video outputs as usable, compared with 95.0\% for Seedance 2.0, an observed difference of 3.2 percentage points. Under the deployment configurations and cost accounting protocol described in Section~\ref{sec:evaluation}, the mean end-to-end production cost per 20-second video for self-hosted TianMu-Video was approximately 1/155 that of Seedance 2.0 accessed through its commercial API (Figure~\ref{fig:system-cost}). In a separate blinded comparison under matched generation conditions, the final post-trained generator achieved a human preference rate of 76.4\% over its base checkpoint, excluding ties (Section~\ref{sec:ablations}).

To make these findings reproducible and useful beyond our deployment, we plan to release an open pipeline spanning data preparation, model post-training, inference, agent workflows, and evaluation. Alongside the implementation, we aim to provide the configurations and cost records needed to reproduce the main comparisons and ablations, with the available artifacts and external dependencies documented explicitly.

The contributions of this report are organized around three elements:
\begin{itemize}
\item \textbf{Model-aware agent design for scalable production.} We organize video creation around generator capabilities, separating generation strategy from orchestration. Native multi-shot and image-assisted shot-by-shot generation can each be executed through a fixed workflow or agentic planning. Controlled comparisons examine when these choices improve delivered quality relative to their complete production cost.
\item \textbf{E-commerce data construction and model post-training.} We combine livestream-derived presenter and product demonstrations with scenario-driven synthetic data produced through skills, agents, and stronger generators. We organize domain adaptation into SFT, RL, and few-step distillation on LTX and H3, documenting shared recipe elements and necessary backbone-specific settings.
\item \textbf{Application-grounded evaluation of quality and cost.} We define a benchmark spanning creative formats and conditioning modes, with separate prompt-quality and video-quality criteria. Blinded human Arena comparisons provide the principal quality evidence, supported by dimension-level diagnosis and all-attempt production costs. 
\end{itemize}
\section{Related Work}
\label{sec:related}
\subsection{Video Generation for E-Commerce}
Open-weight models such as HunyuanVideo, Wan, LTX, and MiniMax H3 provide reusable foundations for domain adaptation~\cite{hunyuan,wan,ltx,h3}. LTX emphasizes efficient generation, with LTX-2.3 and LTX-2.5 extending its audio-video capabilities~\cite{ltx23,ltx25}; MiniMax H3 leads open-weight models on Artificial Analysis's text-to-video-with-audio leaderboard as of November 1, 2026~\cite{aavideo}. Proprietary models including Kling 3.0/4.0, HappyHorse, and Seedance 2.0/2.5 advance reference control, multi-shot generation, and editing~\cite{kling,kling4,happyhorse,seedance2,seedance25}. Among them, Seedance 2.5 ranks first on the same evaluator's image-to-video-with-audio leaderboard at that date~\cite{aavideo}.

Product-centric work places greater emphasis on identity preservation and video production requirements: AdSpark introduces product-conditioned advertising data and evaluation~\cite{adspark}. Boreal-H3 explores advertising-oriented post-training of H3~\cite{boreal}. General-purpose preference rankings, however, do not establish whether a generator preserves a particular product while completing a required demonstration. TianMu therefore centers the comparison on usable output under a production budget, with particular emphasis on product fidelity and required action completion.

\subsection{Video Model Adaptation and Acceleration}
Panda-70M and OpenVid-1M demonstrate scalable captioning and quality-oriented video curation~\cite{panda,openvid}. MiraData adds long clips and structured captions, VideoUFO organizes collection around user demand, and SpatialVID adds camera and spatial annotations~\cite{miradata,videoufo,spatialvid}. OpenS2V-Nexus supplies subject-conditioned triplets and identity-focused evaluation, making it particularly relevant to product-grounded generation~\cite{opens2v}. Beyond supervised adaptation, preference optimization and reward-based learning offer complementary post-training routes. ViPO introduces Poly-DPO to improve robustness to noisy preference data and enable preference optimization at scale~\cite{vipo}. RewardDance develops generative VLM reward models, scaling model size and conditioning context to guide image and video generation~\cite{rewarddance}. DanceGRPO and Flow-GRPO explore reward-based policy optimization~\cite{dancegrpo,flowgrpo}, while DiffusionNFT uses reward-informed positive and negative samples in a forward-process flow-matching objective, decoupling optimization from the sampling solver~\cite{diffusionnft}. These datasets and learning objectives provide complementary foundations for domain adaptation. TianMu focuses on the supervision needed for product fidelity and action execution: product-grounded curation, temporal action annotation, and targeted synthesis for recurring failures.

Sampling acceleration offers a complementary route to efficiency. Progressive distillation reduces teacher sampling steps, DMD2 uses distribution matching, and rCM uses consistency-based distillation~\cite{progressive,dmd2,rcm}. Parallel Decoding Distillation (PDD) instead predicts multiple denoising substeps per network evaluation using trajectory supervision~\cite{pdd}. The H3 ecosystem now includes LightX2V Turbo and community Turbo LoRAs, Alibaba PAI's PDD-based eight-step adapters, PTD trajectory-distilled LoRAs, and DMAD four-step adapters~\cite{h3light,h3larry,h3pai,ptd,dmad}. FastH3 combines sparse attention with step distillation~\cite{fasth3}, while VideoDeltaNet combines hybrid attention with few-step distillation on H3~\cite{vdnh3}. TianMu examines how domain post-training, distillation, and runtime optimization jointly affect product fidelity, action completion, and generation cost. Component ablations and comparisons with available accelerators isolate the effects of these choices.

\subsection{Agent-Based Video Production}
VideoDirectorGPT and VideoStudio use structured plans and visual references to coordinate multi-scene generation~\cite{videodirector,videostudio}. SPAgent addresses capability-based tool selection, while VISTA and Co-Director refine prompts or creative decisions using generated-output feedback~\cite{spagent,vista,codirector}. Learning-based approaches include VideoAgent for embodied planning, MVAgent for orchestration with frozen generators, and TempAct for joint planner--executor optimization~\cite{videoagent,mvagent,tempact}. These approaches connect high-level production requirements to generation through planning, tool selection, and feedback. TianMu-Video studies how capability-aware planning works with domain-adapted, accelerated video generators to meet e-commerce production requirements at lower cost. Its planner uses generator capabilities and output feedback to select executable shots and revise requests.

Image generation and editing can supply first frames and shared shot references. DreamBooth and IP-Adapter establish subject-specific adaptation and image-prompt conditioning~\cite{dreambooth,ipadapter}; Qwen-Image, Seedream, and FLUX advance text rendering, composition, and consistent editing~\cite{qwenimage,seedream4,kontext}. Products including FLUX.2, Seedream 5.0 Pro, Gemini image generation, and GPT Image expose related capabilities for tool-based workflows~\cite{flux2,seedream5,geminiimage,gptimage}. In TianMu-Video, image tools establish product appearance before the generator renders motion.

Industrial workflows also include programmatic composition through Remotion Agent Skills and generation orchestration through Higgsfield and Creatify Ad Agent~\cite{remotion,higgsfield,creatify}. These workflows illustrate alternative ways to allocate work between reference-preserving composition and generative tools.

\subsection{Evaluation of Video Generation Systems}
VBench, VBench++, and EvalCrafter assess perceptual, temporal, and semantic quality~\cite{vbench,vbenchpp,evalcrafter}. More diagnostic evaluations target intrinsic faithfulness (VBench-2.0), compositional binding (T2V-CompBench), action-centric physical plausibility (VideoPhy-2), and subject identity (OpenS2V-Eval)~\cite{vbench2,compbench,videophy2,opens2v}. VideoScore and VideoScore2 learn human-aligned evaluators, while VideoGen-RewardBench tests pairwise reward judgments~\cite{videoscore,videoscore2,videogenreward}. Audio-video VABench evaluates synchronization and cross-modal consistency~\cite{avbench}.

Commercial requirements introduce additional evaluation targets. EVBench tests product categories, details, usage, and camera control; AdSpark pairs product references with advertising videos and evaluates product fidelity alongside narrative and advertising quality~\cite{evbench,adspark}. GenAD-Bench, introduced with Co-Director, tests creative planning for fictional products~\cite{codirector,genadbench}. Creatify's VideoAdAgent Bench evaluates end-to-end ad-production agents~\cite{vabench}. E-VAds addresses commercial-intent understanding rather than generation~\cite{evads}. These domain benchmarks are closer to TianMu-Video's task than general video-quality rankings. Nevertheless, separate quality dimensions and pairwise preferences answer different questions from successful delivery at a given budget: a visually strong clip may still fail product or action requirements. TianMu-Video uses task-grounded human Arena comparisons as its primary quality evidence, complemented by prompt and video diagnostics, usability annotations, and all-attempt cost. It separates fixed-conditioning generator tests from system tests under the same video production requirements. These two units of comparison distinguish checkpoint-level preference from the performance of a complete workflow.
\section{Agent Design}
\label{sec:agent}
The quality and cost of a video production system depend on both the underlying generator and how the production task is organized around it. A generator with limited native multi-shot capability may still support competitive video production when image generation establishes shot appearance and composition before video synthesis. Conversely, a generator with stronger multi-shot capabilities may benefit from receiving a coherent sequence directly, avoiding unnecessary decomposition and intermediate asset construction. \textbf{The appropriate division of work between the agent, image tools, and video generator therefore depends on the capabilities and costs of the selected models.}

Prior work studies structured multi-scene generation~\cite{videodirector,videostudio} and adaptive task decomposition and model selection~\cite{spagent}. TianMu-Video adopts this principle through two complementary design choices: \textbf{generation strategy}, which determines how visual content is constructed, and \textbf{orchestration}, which determines how production decisions are made and revised. The two generation strategies are native multi-shot and image-assisted shot-by-shot generation; each can be organized through a fixed workflow or agentic planning when supported by the selected generator. These configurations define two within-strategy comparisons of orchestration and a cross-strategy comparison of complete systems.

\subsection{Model-Aware Generation}
Given product information, reference assets, and video production requirements, the system must preserve product identity and satisfy the requested demonstrations while choosing how to construct the video. The requirements specify what the output must communicate; they generally leave flexibility in shot decomposition, visual composition, and tool use. TianMu-Video uses this flexibility to assign different parts of the generation task to suitable components.

\textbf{Native Multi-Shot.} This strategy provides the video generator with a coordinated description of the intended shots, their relationships, and relevant reference assets. The generator is responsible for producing motion and maintaining continuity across the generated sequence. Planning focuses on expressing the narrative and product requirements in a form that the model can execute. The content-level plan associates presentation content and motion intentions with selected image references. The execution interface carries a generation prompt together with supported controls for duration, resolution, aspect ratio, random seed, first-frame conditioning, audio, and reference frames. These controls are instantiated according to the active backend; a shot-level workflow representation does not itself specify a generator-native sequence interface.

\paragraph{Task-aligned condition construction.}
Our task-adapted planning VLM connects product evidence to generation conditions through two complementary capabilities. Shot planning jointly organizes the presentation content, selected reference images, shot order, and intended motion. Prompt enhancement then refines a shot's image and intent into a generation description, distinguishing desired camera or subject motion from the product structure, visible markings, and appearance that should remain stable. \textbf{The planning interface couples what a shot communicates with the visual evidence and motion conditions used to produce it.}

This division supports both generation strategies. A coordinated plan supplies the semantic content for a native multi-shot request; individual image--motion pairs supply shot-level conditions for image-assisted generation. The selected generator's input mode determines how those conditions enter execution. Planning and condition enhancement thus give the agent a reusable interface for allocating production work around different generation capabilities.

\textbf{Image-Assisted Shot-by-Shot.} This strategy separates appearance construction from motion generation, drawing on reference-based multi-scene generation and image editing~\cite{videostudio,ipadapter,kontext}. The system first constructs reference images for individual shots using shared product assets and visual specifications. These images establish product appearance, scene layout, and composition. The video generator then animates each shot, after which the resulting clips are assembled into the final video. Cross-shot preparation reuses product references and makes their relationships to individual shots explicit. In the workflow implementation, multiple video nodes can share a first-frame asset or reference the output of an image-construction node. This provides a common visual anchor while allowing motion conditions to vary across shots.

\paragraph{Product evidence throughout shot preparation.}
Reference selection establishes which source images support the intended presentation. Shot planning carries those image references into the content and motion description, and prompt enhancement expresses which visible attributes should persist during animation. Reference-guided image assessment adds a check on prepared assets by comparing a processed image with its original product reference. These capabilities connect selection, planning, conditioning, and asset inspection around the same product evidence. They provide the image-assisted strategy with a task-specific basis for constructing and checking shot conditions before video synthesis.

\begin{figure}[!htbp]
\centering
\includegraphics[width=\linewidth]{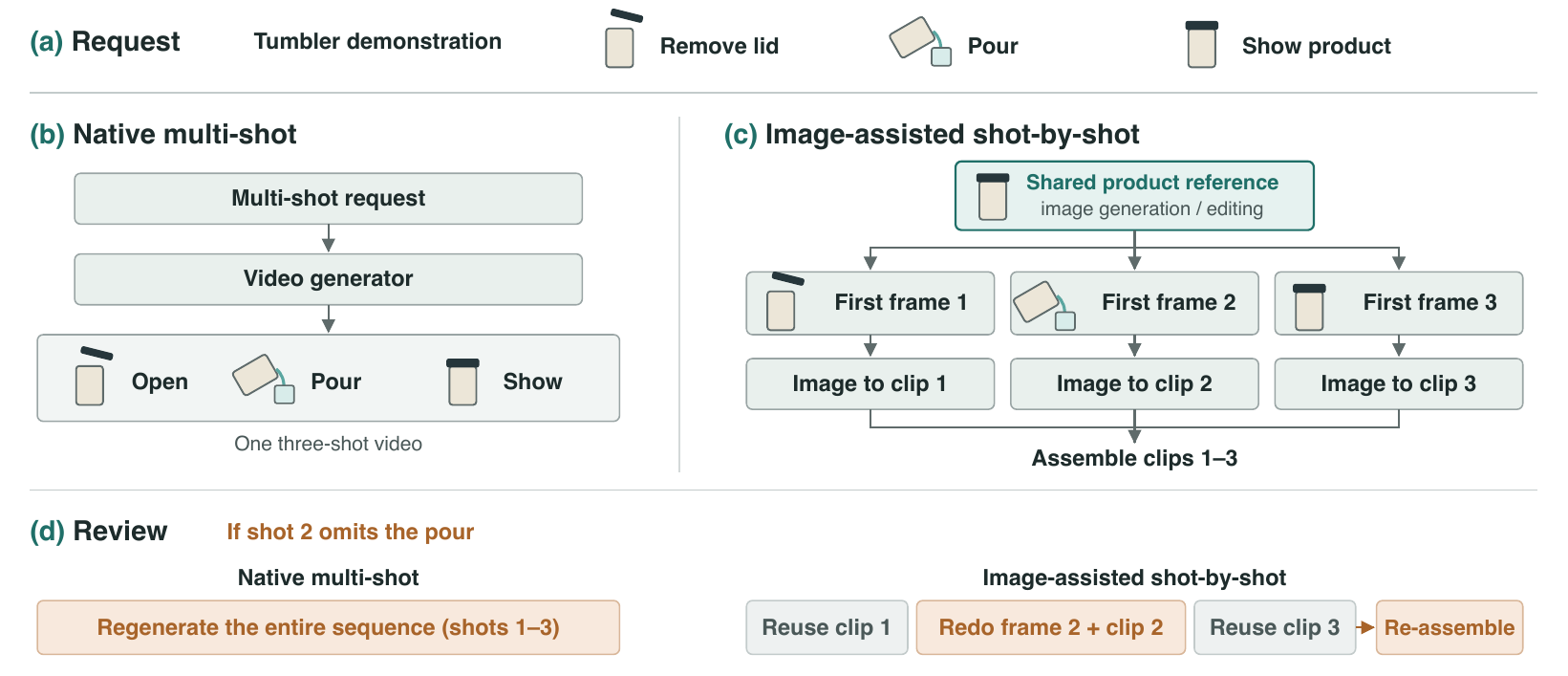}
\caption{One brief, two generation strategies. (a) A three-shot tumbler brief. (b) Native multi-shot generation renders the sequence in one request. (c) Image-assisted generation first builds a shared product reference, derives one first frame per shot, animates each frame into a clip, and assembles the clips. (d) If shot 2 omits the pour, the native strategy regenerates the entire sequence, whereas the image-assisted strategy redoes only frame 2 and clip 2, reuses the other shots, and re-assembles the video.}
\label{fig:production-case}
\end{figure}

Figure~\ref{fig:production-case} illustrates how this choice affects revision when a requested action is missing. Native multi-shot generation assigns more of the temporal and cross-shot structure to the video model. Image-assisted generation resolves more appearance and composition decisions before video synthesis, while introducing additional reference-generation and assembly operations. The latter is suitable only when the required content can be decomposed without losing essential action continuity or changing the intended product demonstration.

For H3 and LTX~\cite{h3,ltx23,ltx25}, the distinction changes the unit of comparison. Fixing the shot conditions isolates the generator. Fixing the original brief lets each system choose how to prepare references and render the sequence, with the cost of every intermediate asset charged to that system.

\subsection{Adaptive Planning and Execution}
\label{sec:adaptive-planning}
A suitable generation strategy establishes the division of work, but individual requests still differ in asset availability, action complexity, and intermediate output quality. TianMu-Video therefore separates reusable production capabilities from the decisions that invoke them.

Tools expose individual execution operations, including image generation or editing, video generation, and video assembly. Skills specify task instructions, input requirements, expected outputs, and tool-use constraints. The model-facing contracts connect product information, reference assets, and presentation requirements to selected image references, shot plans, generation conditions, or assessment decisions. The learned capabilities supply semantic decisions; the orchestration layer determines when to request them and how to connect their outputs to execution.

The execution layer maintains session context and a declarative workflow graph. Nodes identify operations, parameters, input dependencies, and generated assets; explicit references connect one node's output to another node's input. Session events and generation logs record tool calls, outputs, elapsed time, and execution errors. These records support output tracing and reuse without requiring every revision to regenerate the entire video.

\paragraph{Learned production skills.}
We instantiate content preparation with a shared, task-adapted VLM. Task instructions select the capability and its output protocol, allowing the same learned model to serve several stages of production.

Each skill returns information its consumer can use directly. Asset selection returns source-image references; shot planning associates those references with presentation content and motion; prompt enhancement returns image-grounded motion and preservation conditions; image assessment returns judgments on a prepared asset relative to its source. This organization keeps a shot's content, evidence, and generation conditions connected as work passes between skills. The model supplies task decisions, while the orchestration choice determines their order of invocation and revision. Appendix~\ref{app:judge-planner-planner} describes the multi-task adaptation that develops these capabilities.

\textbf{Fixed Workflow.} A predefined procedure determines the skill sequence, parameter rules, and permitted branches. It may include conditional checks and retries, but the available responses are specified in advance. This configuration provides a controlled reference for measuring the effect of the generation strategy without introducing open-ended planning decisions.

\textbf{Agentic Planning.} The agent selects and composes skills based on the current requirements, available assets, generator capabilities, and execution results. Feedback-driven video agents provide related approaches to iterative refinement~\cite{vista,codirector}. When preparing a request, the planner uses the generator configuration to select a supported conditioning mode and follow its guidance on duration, resolution, prompt format, and shot organization.

The agent can prepare or edit references, organize a request as a direct generation call or a shot-level workflow, and revise prompts, reference conditions, or shot decomposition. The workflow engine resolves node dependencies and assembles the resulting clips. For a local revision, the caller identifies which assets can be reused, leaving the modified node and its affected downstream nodes for the engine to rerun.

The user can confirm the plan and reference assets before generation and request revisions after inspecting an output. Execution logs identify the operations associated with each attempt.

\paragraph{Product-grounded feedback.}
\label{sec:product-feedback}
TianMu-Video-Judge receives the candidate video, the generation prompt issued for that video, the first product reference image, and the product name. The prompt specifies the requested action, while the reference and name identify the product to preserve. The Judge returns a Boolean \texttt{pass} decision and a principal defect category for a rejection. The agent can use this feedback when revising the request. Section~\ref{sec:judge-assessment} evaluates the Judge against human review decisions. Appendix~\ref{app:judge-planner-judge} describes its supervision.

The same failure can prompt different interventions. If a prepared image already depicts the wrong product, the agent can replace the reference before rendering again. If the initial frame depicts the correct object but the requested manipulation never occurs, the executed motion condition and the failed video form a training example for Section~\ref{sec:rl-reward}. Holding the product and brief fixed preserves the evidence needed to verify a correction.

\subsection{Production Configurations}
The two design choices yield the four production configurations in Table~\ref{tab:agent-configurations}.

\begin{table}[!htb]
\centering
\small
\renewcommand{\arraystretch}{1.08}
\begin{tabular}{@{}p{0.18\linewidth}p{0.35\linewidth}p{0.39\linewidth}@{}}
\toprule
\textbf{Orchestration} & \textbf{Native Multi-Shot} & \textbf{Image-Assisted Shot-by-Shot} \\
\midrule
Fixed Workflow & Predefined multi-shot request construction and execution & Predefined reference construction, shot generation, and assembly \\
Agentic Planning & Adaptive preparation and revision of multi-shot requests & Adaptive reference construction, shot generation, and assembly \\
\bottomrule
\end{tabular}
\caption{Production configurations by generation strategy and orchestration.}
\label{tab:agent-configurations}
\end{table}

The native multi-shot route uses H3 and the image-assisted route uses LTX, so the two routes differ in both backbone and production strategy. Section~\ref{sec:quality-cost} evaluates the contribution of orchestration by comparing direct and agent-orchestrated generation on the same briefs within each generator checkpoint.
\FloatBarrier
\section{Model Training}
\label{sec:training}
\begin{figure}[!htbp]
\centering
\includegraphics[width=\linewidth]{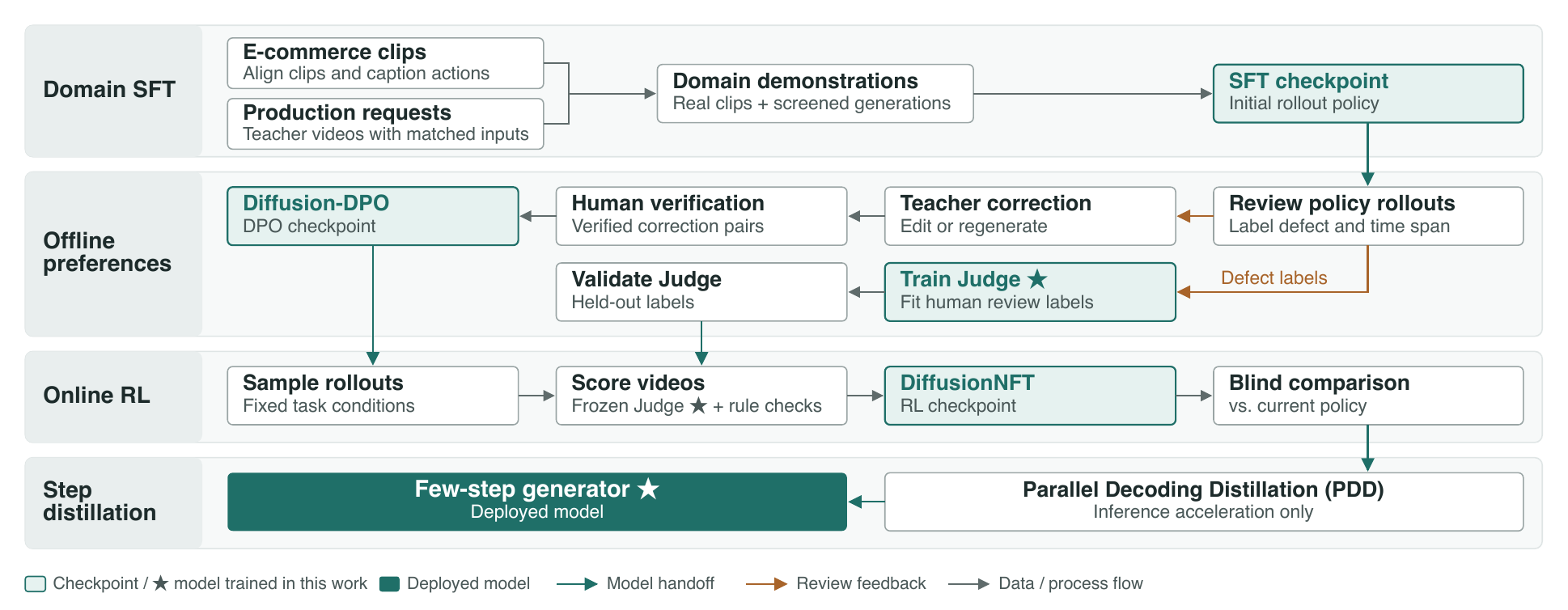}
\caption{Generator post-training and step distillation. E-commerce clips and teacher demonstrations train the SFT policy. Reviewed rollouts supply verified correction pairs for Diffusion-DPO and defect labels for the Judge, which stays frozen during online RL. The RL checkpoint is evaluated by blind comparison and then distilled with PDD into the deployed few-step generator; distillation accelerates inference and is not part of the quality evaluation.}
\label{fig:training-recipe}
\end{figure}

We train the generator on the conditions the agent actually issues. Domain SFT supplies the initial policy. Its failures identify requests for preference learning and online reinforcement learning. We evaluated the final online RL checkpoint before deployment. Step distillation then reduces the number of denoising evaluations needed at inference (Figure~\ref{fig:training-recipe}).

\FloatBarrier

\subsection{Model Backbones}
LTX provides the generator for the domain-adaptation and few-step configurations documented here. H3 provides a native multi-shot generation route and can supply teacher candidates~\cite{ltx,ltx23,ltx25,h3}.

\textbf{LTX.} Domain SFT initializes from the pretrained LTX2.5 22B development transformer~\cite{ltx25}, retaining its Gemma4-12B text encoder and projection, video and audio autoencoders, and multimodal generation backbone. The inherited codecs and language-conditioning interface place domain examples in the representation spaces expected by the pretrained generator.

The first-frame condition specifies the initial presenter, product appearance, and scene layout; action text conditions the subsequent manipulation, and aligned video and audio supply training targets. Adaptation updates low-rank adapters on video self-attention, text cross-attention, and video feed-forward projections. Audio-specific attention, cross-modal projections, and audio feed-forward projections retain their pretrained weights while the audio branch remains active in the joint audiovisual computation.

This adaptation changes the video-side parameterization while retaining the inherited backbone structure and representation components. Section~\ref{sec:sft-methods} defines the conditioning masks and training objective; Appendix~\ref{app:sft-config} describes how the two data sources supervise this adaptation. The PDD configuration uses a separately specified initialization, detailed in Appendix~\ref{app:tmacc-training}.

\textbf{H3.} H3 supports audiovisual generation with multimodal references, including first/last-frame and omni-reference variants~\cite{h3}. Its role depends on the request: it can render a complete multi-shot brief, or supply a candidate for human verification during pair construction. The LTX adapter and distillation settings in this section apply to the corresponding LTX runs.

These backbones connect to the generation strategies in Section~\ref{sec:agent}: the study pairs LTX with image-assisted shot-by-shot generation and H3 with native multi-shot generation. These are system configurations rather than restrictions of the underlying architectures. Backbone-level comparisons require matched conditioning and inference settings; complete-system comparisons additionally account for the agent's generation strategy. The evaluation protocol is defined in Section~\ref{sec:evaluation}.

\subsection{Supervised Fine-Tuning}
\label{sec:domain-sft}
We construct domain supervision around product appearance, action progression, and spoken explanation, and use SFT to turn this supervision into generation capability. The data pipeline exports temporally aligned reference frames, action text, video, and audio. The training interface distinguishes the initial visual state, subsequent action conditions, and generated targets within the same presentation interval.

\subsubsection{Data Pipeline}
\label{sec:data-pipeline}
We build SFT examples from livestream demonstrations and from production requests executed by a teacher model (Figure~\ref{fig:training-recipe}). Both sources pair a generation condition with a video that demonstrates the requested action.

\noindent\textbf{(a) Demonstrations from livestream replays}\par
\begin{figure}[!htbp]
\centering
\includegraphics[width=\linewidth]{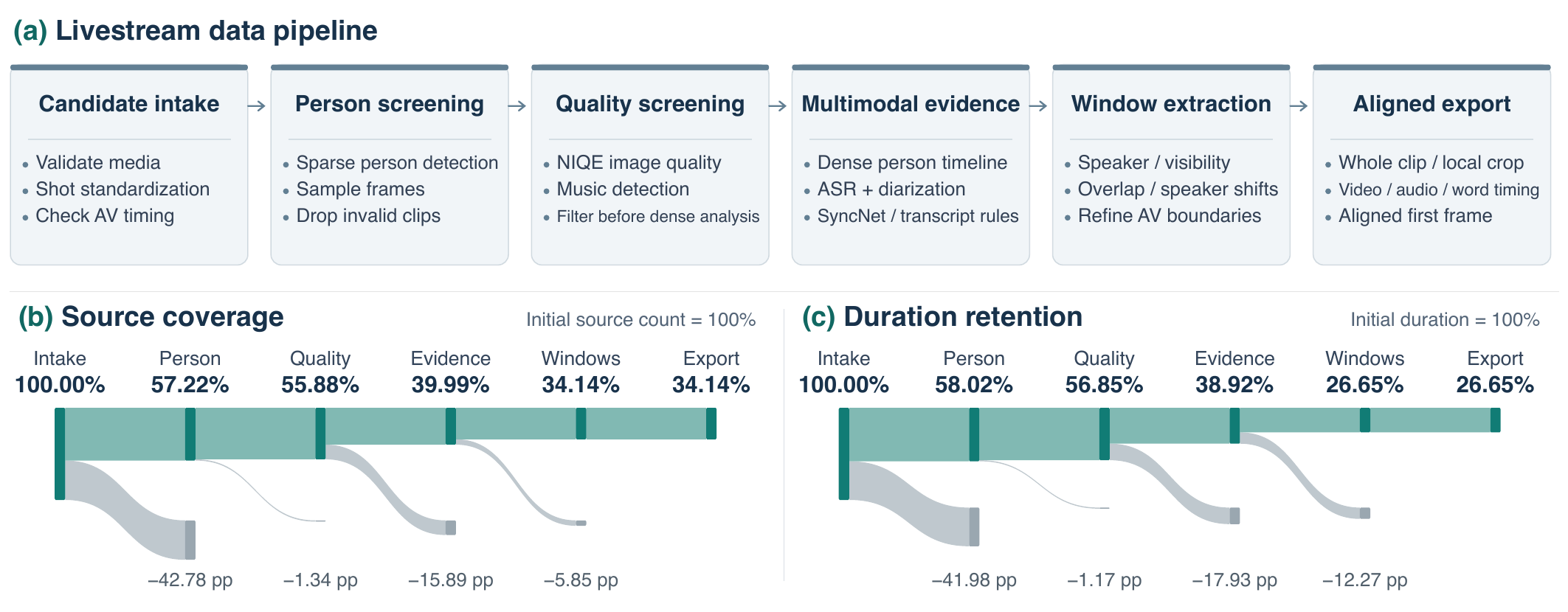}
\caption{Livestream data processing and retention. (a) The six-stage pipeline converts livestream replays into training clips with aligned video, audio, and word timestamps. (b) Source coverage and (c) duration retention are measured relative to the initial source count and duration of the same cohort, respectively. The exported clips cover 34.14\% of the original sources and retain 26.65\% of the original duration. Gray branches show the loss at each stage in percentage points. Each source is counted once per stage, even if it yields multiple clips.}
\label{fig:data-retention}
\end{figure}

\nopagebreak
We screen replays for visible presenters, image quality, and product-related speech. We then use speaker turns, word timestamps, and audiovisual alignment to identify continuous intervals in which one presenter explains or handles the product. For each retained interval, we select a clear first frame, crop the video and audio to the same boundaries, and caption the visible actions in temporal order. After screening and segmenting more than 15 million livestream replays, we retained over 3 million training samples totaling more than 10,000 hours of footage. Figure~\ref{fig:data-retention} traces how much of one livestream cohort survives screening and window extraction. Appendix~\ref{app:data-config} gives the selection rules, and Appendix~\ref{app:domain-composition} reports the corpus composition.

\FloatBarrier
For each retained livestream clip, TianMu-Video-Captioner produces an ordered action sequence and a Chinese summary. These captions describe what happens after the first frame. In Figure~\ref{fig:action-captions}, the presenter removes a coat and reaches toward a clothing pile. TianMu-Video-Captioner captures both actions, while Qwen3.5-122B also describes hanging coats on a rack. Appendix~\ref{app:captioner-config} gives the captioner training and evaluation details.

\par\medskip\noindent
\begin{minipage}{\linewidth}
\captionsetup{type=figure}
\centering
\includegraphics[width=\linewidth]{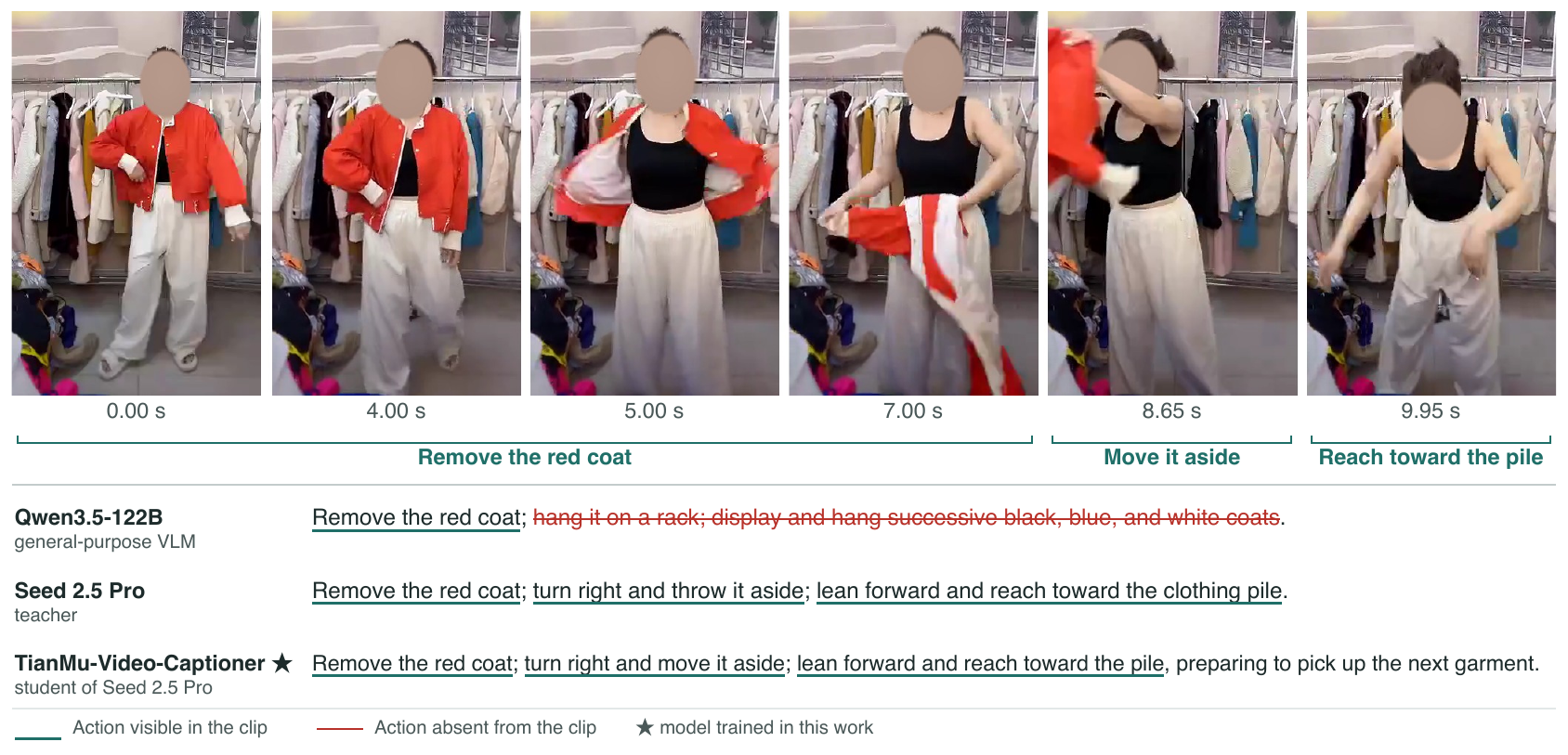}
\caption{Action captions for one 10-second livestream clip. Frames show the source timeline; all three captions describe the whole clip and are excerpted in English translation. Teal underlines mark actions visible in the clip; red strikethrough marks actions absent from it. Qwen3.5-122B keeps the opening action but adds rack-hanging steps that never occur. TianMu-Video-Captioner, trained on reviewed captions from its teacher Seed 2.5 Pro, matches the teacher's action sequence. Faces are obscured for publication.}
\label{fig:action-captions}
\end{minipage}\par\medskip

\noindent\textbf{(b) Teacher demonstrations from production requests}\par\nopagebreak
We draw requests at scale from the production task distribution. For each request, the teacher video model receives the same agent-prepared prompt and reference assets as the target model. We use rejection sampling to retain videos that preserve the referenced product and complete the requested demonstration. Each accepted video is paired with the original generation conditions for SFT.
\FloatBarrier

\subsubsection{SFT}
\label{sec:sft-methods}
\textbf{Conditioning and supervision.}
For both livestream and teacher-generated demonstrations, the first frame establishes the product, presenter, and scene. The text specifies how the action should unfold. When preprocessing action captions, we remove opening descriptions of static details already visible in the first frame and retain the action clauses. During training, first-frame video tokens remain clean, with timestep zero, and are excluded from the loss. Subsequent video tokens and aligned audio provide the generation targets.

\textbf{Training objective and cache reuse.}
We train video-side LoRA adapters with the joint audio--video velocity-prediction objective used by LTX~\cite{ltx_flexible_training},
\begin{equation}
\mathcal{L}_{\mathrm{SFT}}=\mathcal{L}_v+\mathcal{L}_a,
\end{equation}
where each term is a squared velocity error averaged over valid target tokens and latent channels. The two modalities receive equal weight. Audio contributes to the objective through the joint forward pass while audio-specific and cross-modal projections retain their pretrained weights. We cache the deterministic video, audio, and text representations. Each training step reuses these representations with fresh noise and independently sampled video and audio timesteps. The resulting checkpoint initializes the generator for preference learning. Appendix~\ref{app:sft-config} describes the targets provided by each data source.
\FloatBarrier

\subsection{Reinforcement Learning and Preference Optimization}
\label{sec:rl-reward}
Offline DPO trains the generator on human-verified preferences between failed videos and their corrections. Starting from the DPO checkpoint, online RL samples new videos for the same task conditions and uses a Judge evaluated against human preferences to score the candidates (Figure~\ref{fig:training-recipe}).

\subsubsection{Offline preference learning from failed rollouts}
For an agent-produced condition $x$ comprising a prompt and its available references, the deployed or supervised generator produces $v \sim \pi(\cdot\mid x)$. We select tasks that fail automated review and retain the original condition. A human annotator identifies the defect, its time span, and the evidence required for a successful correction. An absent contact event, for example, requires visible contact with the specified product. A change in framing alone cannot resolve it.

The training design provides two ways to obtain a candidate correction. A stronger teacher can edit the failed video using the localized defect, or generate another video directly under the original condition. H3 and Seedance are candidate sources. A reviewer inspects both videos against the same references and brief, including the content outside the edited interval. Only a verified ordering enters the pair set as $(x,v^+,v^-)$. An edit that fixes the hand motion but changes the product identity cannot serve as a positive merely because it came from the teacher.

We fit the generator to verified within-request preferences using Diffusion-DPO~\cite{diffusiondpo}. The starting policy supplies the reference. After online RL, we compared the final checkpoint with the generator before domain SFT on 300 matched single-shot tasks using blinded human judgments (Section~\ref{sec:ablations}).

\subsubsection{Online reinforcement learning with rollout rewards}
For each selected request, we hold the agent-produced condition fixed and sample fresh videos from the current generator. We score each rollout with the frozen TianMu-Video-Judge checkpoint and the screening inputs defined in Section~\ref{sec:adaptive-planning}. The Judge score is the probability assigned to \texttt{true} in the model's native \texttt{pass} field. The rollout reward also incorporates rule-based checks for visual quality, including sharpness and brightness. We update the generator with DiffusionNFT~\cite{diffusionnft} using reward differences within each group.

\textbf{Agreement with human rollout preferences.} TianMu-Video-Judge achieved 67.7\% agreement with human preferences, compared with 56.5\% for the strongest baseline, VideoReward (Table~\ref{tab:rl-reward-agreement}).

\begin{table}[!htbp]
\centering\small
\renewcommand{\arraystretch}{1.15}
\begin{tabular}{@{}lr@{}}
\toprule
\textbf{Reward model} & \textbf{Pairwise preference agreement} \\
\midrule
VideoReward & 56.5\% \\
VisionReward-Video & 48.4\% \\
UnifiedReward-2.0-8B & 50.0\% \\
\textbf{TianMu-Video-Judge} & \textbf{67.7\%} \\
\bottomrule
\end{tabular}
\caption{We randomly sampled 186 video pairs from online RL rollouts and obtained a human preference for each pair. Agreement is the percentage of pairs for which the model ranked the human-preferred video higher. For ranking, we used VideoReward's official overall score and VisionReward-Video's official weighted score over 29 criteria.}
\label{tab:rl-reward-agreement}
\end{table}

\subsection{Few-Step Distillation}
\label{sec:tmacc-distillation}
We use Parallel Decoding Distillation (PDD)~\cite{pdd} to reduce the main denoising stage of LTX-2.5 from eight backbone evaluations to four. The teacher and student start from the official 22B distilled model with the same domain LoRA. During training, we freeze the teacher and the domain LoRA and update the video-related parameters of the student's backbone and PDD output heads.

\begin{figure}[!htbp]
\centering
\includegraphics[width=\linewidth]{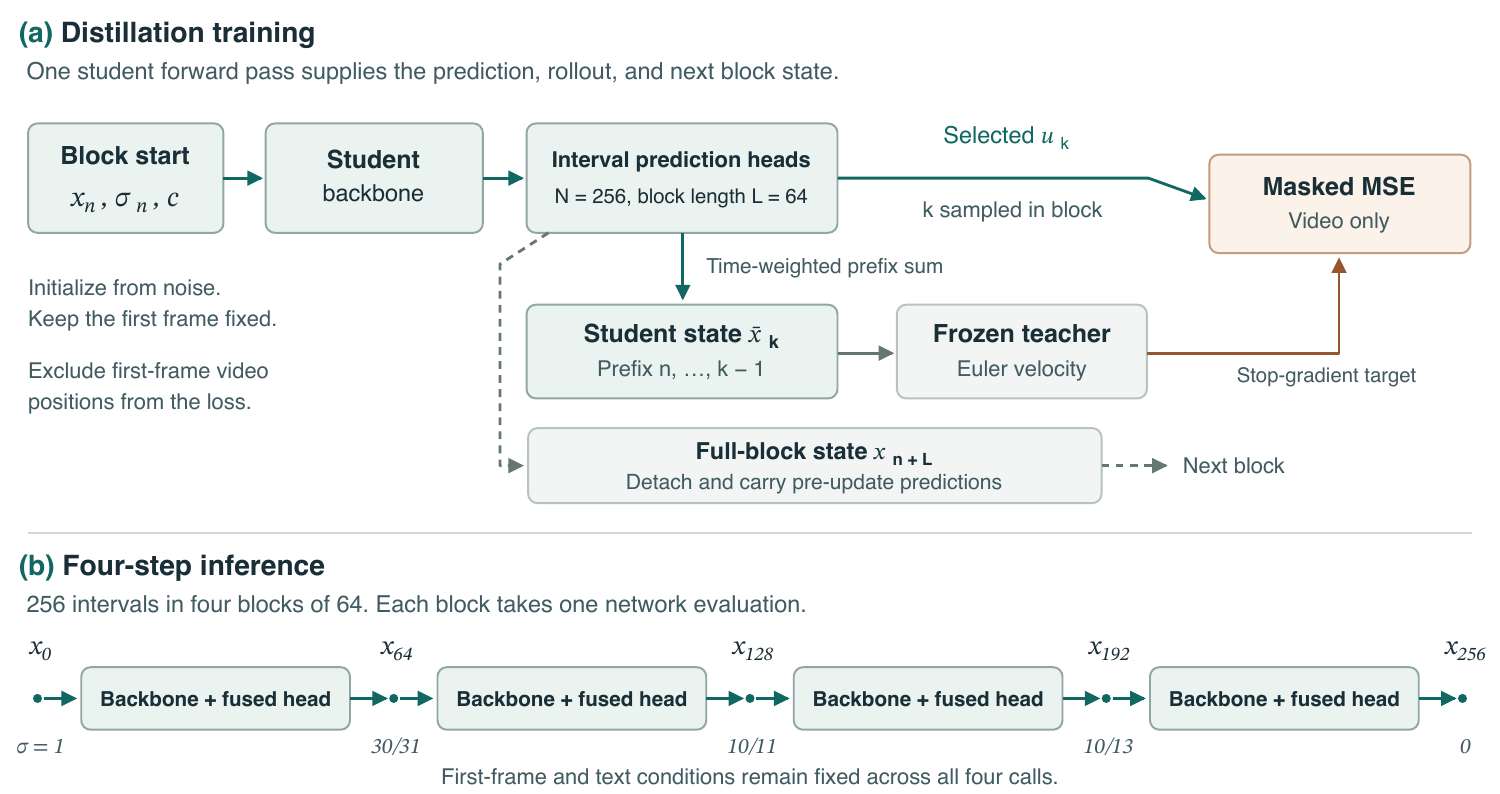}
\caption{PDD for first-frame-conditioned video generation, adapted from~\cite{pdd}. (a) Teacher supervision on the student's trajectory with the first frame held fixed. (b) Four sequential backbone evaluations for main-stage denoising.}
\label{fig:tmacc-pdd-principle}
\end{figure}

We train on 40,000 first-frame and text conditions and a further 9,900 conditions that also include recorded audio. In both settings, we keep the first-frame latent fixed throughout denoising. Following PDD~\cite[Algorithm~3]{pdd}, the student predicts velocities for all intervals in a block from the block-start state $x_n$ at noise level $\sigma_n$. To compute the training loss, we sample one interval $k$ in that block. For this interval, the frozen teacher supplies the Euler velocity at the state $\bar{x}_k$ reached by the student at noise level $\sigma_k$. Both models receive the same conditioning $c$. With $M$ denoting the latent elements of the generated video frames, the loss for interval $k$ is
\begin{equation}
\mathcal{L}_{\mathrm{video},k}
= \frac{1}{|M|}\sum_{i\in M}
  \left( [u_{\theta,k}(x_n,\sigma_n,c)]_i
       - [v_T(\bar{x}_k,\sigma_k,c)]_i \right)^2 .
\label{eq:tmacc-pdd-loss}
\end{equation}

For inference, we partition the 256 trajectory intervals into four blocks of 64. Within each block, we fuse the student's linear output heads using weights proportional to the interval lengths. The fused head advances the entire block in one backbone evaluation (Figure~\ref{fig:tmacc-pdd-principle}). The four main-stage steps therefore require four network function evaluations (NFE) in total, with no additional guidance passes. Spatial refinement follows a separate schedule. Appendix~\ref{app:tmacc-training} gives the full configuration.
\FloatBarrier
\section{Evaluation}
\label{sec:evaluation}
We compare acceptance and mean end-to-end cost per 20-second video across five systems on the same 500 production requests. On 100 briefs spanning four task types, we evaluate direct and agent-orchestrated generation with both the base and post-trained generators. We compare the post-trained and base generators on 300 single-shot tasks and examine adjacent training stages on a separate set of 100 tasks. For distillation, we sample 100 requests from the 500 used for system evaluation. On 900 human-labeled videos, we test how well TianMu-Video-Judge detects unusable outputs.

\subsection{Evaluation Protocol}
\label{sec:arena}
\textbf{Task construction.} Each request specifies product reference assets, verified attributes, a production brief, and delivery constraints. The brief defines required visual evidence, such as an opened lid or a completed pouring action, while allowing unconstrained composition and shot planning. Evaluation therefore measures satisfaction of the brief rather than similarity to a particular reference video. Table~\ref{tab:benchmark-tracks} defines three task tracks. Creative format, scenario, and conditioning mode provide complementary strata, including presenter-led explanations, outfit-of-the-day (OOTD) presentations, television commercial (TVC) formats, and unboxing.

\begin{table}[htbp]
\centering\small\renewcommand{\arraystretch}{1.18}
\begin{tabular}{@{}p{0.21\linewidth}p{0.34\linewidth}p{0.37\linewidth}@{}}
\toprule
\textbf{Track} & \textbf{Production requirement} & \textbf{Evidence to inspect} \\
\midrule
Product presentation & Show the specified product and its relevant details & Identity, appearance, structure, and visibility of requested features \\
Action demonstration & Show a required use or manipulation & Correct object, action progression, and observable completion state \\
Multi-shot production & Deliver a coherent video satisfying a complete brief & Required content across shots, product consistency, pacing, and overall usability \\
\bottomrule
\end{tabular}
\caption{Evaluation tracks, production requirements, and observable evidence.}
\label{tab:benchmark-tracks}
\end{table}

\begin{figure}[!htbp]
\centering
\includegraphics[width=1.0\linewidth]{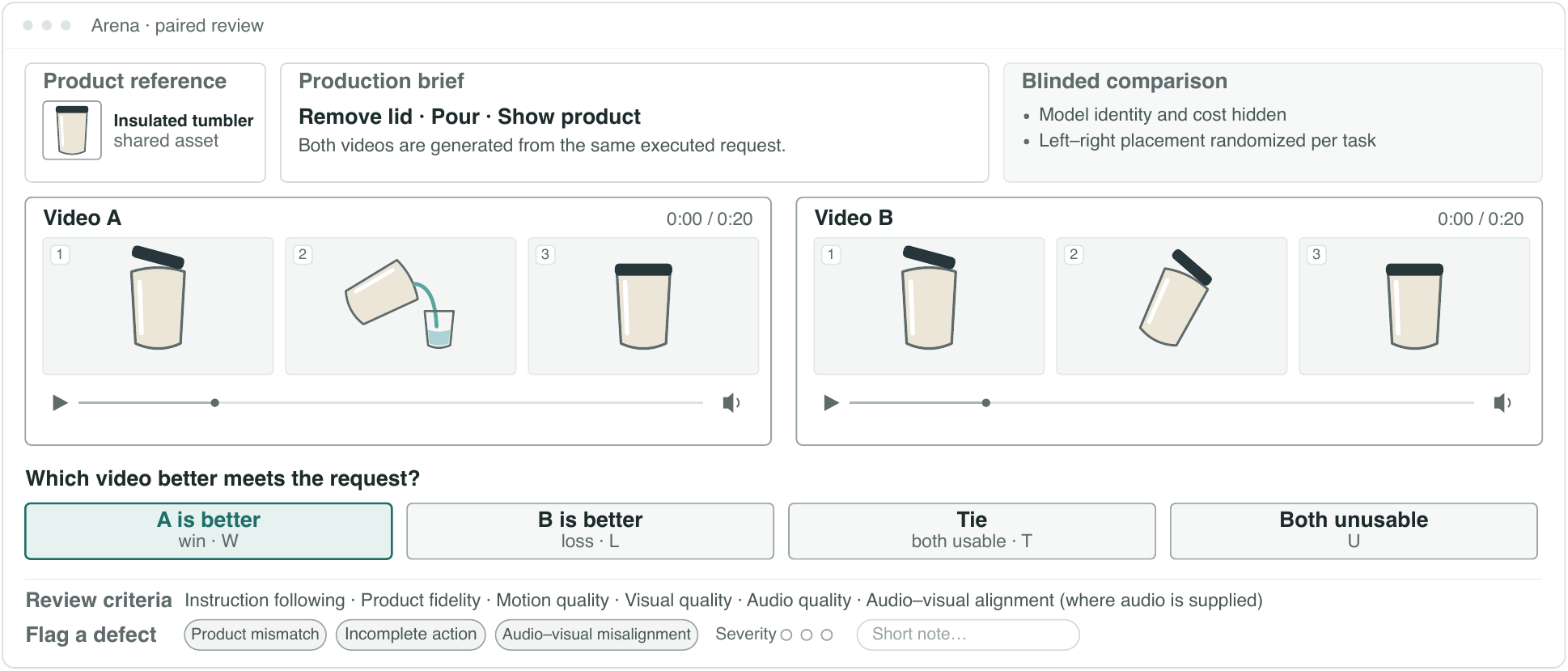}
\caption{Arena interface for blinded paired comparison. Reviewers see the production brief with its product reference and two videos generated from the same executed request, with model identity hidden and left--right placement randomized. They judge overall preference and may flag a defect with its type, severity, and a short note. Votes map to wins (W), losses (L), ties between two usable outputs (T), and both unusable (U); the decisive win rate is $W/(W+L)$ (Section~\ref{sec:ablations}). In the illustrated pair, Video B tilts the tumbler without pouring, an incomplete-action defect.}
\label{fig:arena-interface}
\end{figure}

\textbf{Blinded pairwise evaluation.} The Arena supports comparisons between checkpoints and across video generation models, including commercial systems. Reviewers see the brief, product references, and two outputs for the same request under standardized playback conditions (Figure~\ref{fig:arena-interface}). Model identities and costs are hidden, and left--right placement is randomized. Depending on the evaluation, reviewers judge overall preference or a specified capability, such as product fidelity or action completion. They can also flag defects such as product mismatch or missing content. Human votes determine the ranking. Automated checks support diagnosis of errors such as text drift or poor synchronization.

The sample library contains over 10,000 videos and over 30,000 shots from nine sources, including application workflows, our agents, and third-party generation systems. A unified index links videos and shots to product information, generation conditions, model versions, and evaluation records. The benchmark includes 300 single-shot tasks and a separate set of 100 complete videos. Each single-shot task supplied one matched pair for the checkpoint comparison in Section~\ref{sec:ablations}.

The library groups tasks by individual capability, content template, and end-to-end agent task. It tracks sources and versions and supports stratified sampling and freezing subsets. For future checkpoint evaluations, we recommend fixing the requests and review criteria in advance and assigning products and source videos to data splits before deriving clips or preference pairs.

\textbf{Evaluation criteria.} Within each supported conditioning mode, checkpoint comparisons fix the prompt, assets, output specification, and sampling budget. Controlled system comparisons fix the brief, source assets, and budget while allowing each workflow to prepare references, construct prompts, use tools, and revise outputs. Unsupported interfaces are marked N/A. Reviewers assess instruction following, product fidelity, motion, visual quality, and audio quality where applicable. For runs with supplied audio, reviewers assess audiovisual alignment and exclude the quality of the input recording. Appendix~\ref{app:arena-criteria} gives the mode-specific criteria and the human review protocol.

\textbf{Aggregation.} For paired Arena judgments, we report wins, ties, losses, and both-unusable outcomes (W/T/L/U). The primary checkpoint metric is the win rate among decisive pairs, $W/(W+L)$. A tie denotes two usable outputs of comparable quality. A missing output loses to a usable video, and two missing outputs count as both unusable.

\FloatBarrier
\subsection{System-Level Quality and Cost}
\label{sec:quality-cost}
\paragraph*{System acceptance and end-to-end cost.} We drew 500 requests directly from real video-generation tasks, one per product, without further screening. All five systems received the same briefs and source assets, formatted for each interface. The commercial services were LTX-2.3 Fast, Wan~2.6, Kling~3.0, and Seedance~2.0~\cite{ltx23,wan26,kling,seedance2}. We specified the requested duration and 720p resolution and used the API defaults for the remaining generation settings. Each system delivered one final video per request. A single reviewer judged each video usable or unusable for the brief using the product information and references. For rejected videos, reviewers could record the defect type, severity, and a brief description. For each system, the acceptance rate is the percentage of its 500 videos judged usable. We normalize each system's mean end-to-end cost per 20-second video to that of TianMu-Video ($1\times$).

\begin{figure}[!htbp]
\centering
\includegraphics[width=0.90\linewidth]{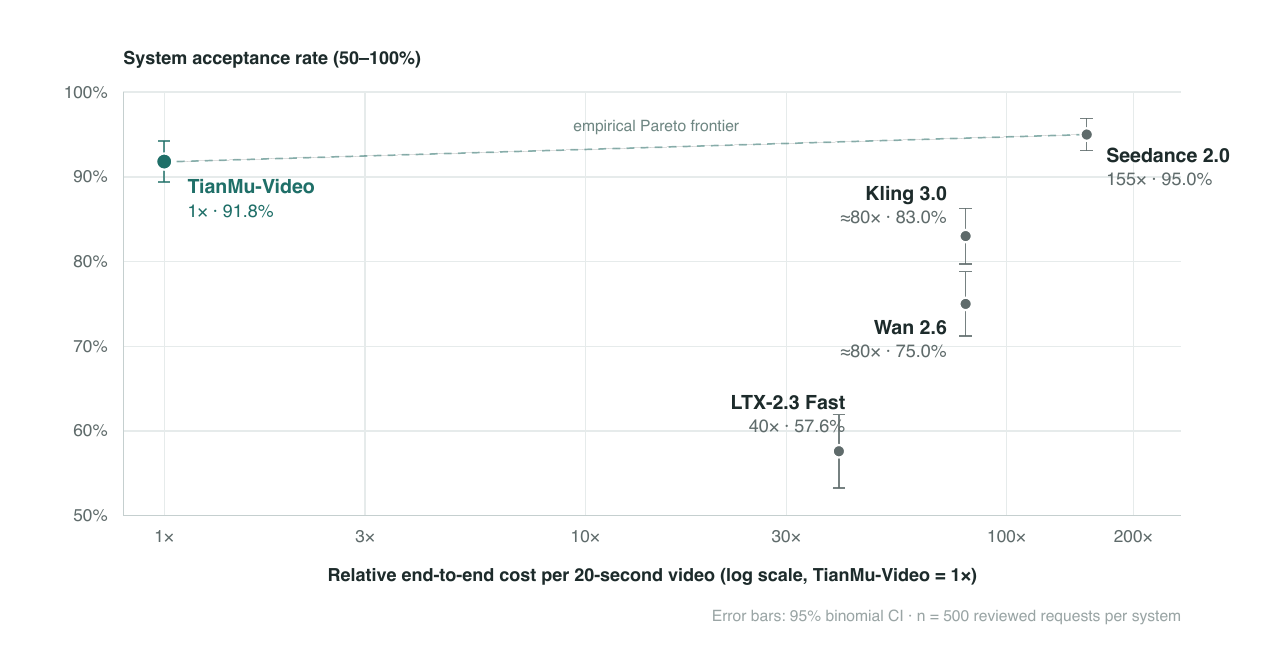}
\caption{Acceptance versus mean end-to-end cost for 20-second videos. Each system generated one video for each of the same 500 production briefs, and a single reviewer judged each video usable or unusable. Costs are normalized to TianMu-Video (1$\times$) and plotted on a logarithmic axis; the vertical axis spans 50--100\%, and error bars show 95\% binomial confidence intervals. The dashed segment connects the two nondominated systems, TianMu-Video (1$\times$, 91.8\%) and Seedance 2.0 (155$\times$, 95.0\%), which together form the empirical Pareto frontier. LTX-2.3 Fast (40$\times$, 57.6\%), Wan 2.6 ($\approx$80$\times$, 75.0\%), and Kling 3.0 ($\approx$80$\times$, 83.0\%) are dominated on both axes.}
\label{fig:system-cost}
\end{figure}

Figure~\ref{fig:system-cost} shows acceptance against mean end-to-end cost. TianMu-Video achieved 91.8\% acceptance (459/500). At approximately $40\times$, $80\times$, and $80\times$ its cost, LTX-2.3 Fast, Wan~2.6, and Kling~3.0 achieved 57.6\%, 75.0\%, and 83.0\% acceptance, respectively. Seedance~2.0 achieved the highest acceptance at 95.0\% (475/500). TianMu-Video was 3.2 percentage points below Seedance at approximately $1/155$ of its end-to-end cost. Among the five systems evaluated, TianMu-Video and Seedance~2.0 lie on the empirical Pareto frontier, with TianMu-Video at the lowest cost and Seedance at the highest acceptance.

The total delivery cost for request $i$ is
\begin{equation}
C_i=C_i^{\mathrm{planning}}+C_i^{\mathrm{image}}+C_i^{\mathrm{video}}+
C_i^{\mathrm{assessment}}+C_i^{\mathrm{assembly}}.
\end{equation}
For commercial APIs, we calculate cost from the requested generation duration and the per-second price. For TianMu-Video, we estimate compute cost from GPU-hours consumed. Each component includes all attempts for request $i$, including retries. We average $C_i$ over the same 500 requests for each system.

\paragraph*{Effects of agent orchestration and generator post-training.} We evaluated 100 briefs spanning four typical e-commerce video tasks. For each brief, we compared direct generation from the original brief with TianMu agent orchestration, using both the generator before domain training (Base) and the post-trained generator. All four configurations used the same source assets. Reviewers judged each completed video against the same usability criterion used in the system comparison.

\begin{table}[!htb]
\centering\small
\begin{tabular}{@{}lrrr@{}}
\toprule
Production method & Base generator & Post-trained generator & Post-training gain \\
\midrule
Direct generation & 18\% & 32\% & $+14$ pp \\
With agent & 38\% & 90\% & $+52$ pp \\
\midrule
Agent gain & $+20$ pp & $+58$ pp & \textemdash \\
\bottomrule
\end{tabular}
\caption{Task acceptance on the same 100 briefs under all four configurations. Changes are in percentage points (pp).}
\label{tab:main-evidence}
\end{table}

Agent orchestration increased acceptance from 32\% to 90\% with the post-trained generator and from 18\% to 38\% with the base generator (Table~\ref{tab:main-evidence}). Viewed across checkpoints, post-training raised acceptance by 14 percentage points under direct generation and by 52 points with orchestration. On these briefs, the gain from post-training was larger when the generator operated within the agent workflow.

\paragraph*{Results by task type.} Action sequences require several actions to be completed in the requested order. Presenter-led explanations feature an on-camera speaker explaining the product. Product showcases emphasize the product's appearance and details, while model demonstrations show the product being worn or used. Table~\ref{tab:system-acceptance-by-task} gives the number of accepted videos for each task type.

\begin{table}[!htb]
\centering\small
\begin{tabular}{@{}lrrrr@{}}
\toprule
& \multicolumn{2}{c}{Direct generation} & \multicolumn{2}{c}{With agent} \\
\cmidrule(lr){2-3}\cmidrule(l){4-5}
Task type & Base & Post-trained & Base & Post-trained \\
\midrule
Action sequence & 0 & 2 & 10 & 20 \\
Presenter-led explanation & 2 & 8 & 10 & 25 \\
Product showcase & 0 & 8 & 8 & 20 \\
Model demonstration & 16 & 14 & 10 & 25 \\
\bottomrule
\end{tabular}
\caption{Number of accepted videos by task type and configuration on the 100-brief evaluation.}
\label{tab:system-acceptance-by-task}
\end{table}

\FloatBarrier
With the post-trained generator, orchestration increased the number of accepted videos in all four categories. Action sequences rose from 2 to 20 and presenter-led explanations from 8 to 25. Together they accounted for 35 of the 58 net additional acceptances (about 60\%). For product showcases, direct generation with the base model yielded no accepted videos. Post-training alone and orchestration alone each yielded eight, and their combination yielded 20.

For model demonstrations, the direction of the orchestration effect varied with the checkpoint. With the base generator, the number accepted fell from 16 to 10 when orchestration was enabled. With the post-trained generator, it rose from 14 to 25 on the same briefs. The post-trained generator with orchestration had the highest accepted count in each category, although orchestration with the base generator did not improve every task type.

\FloatBarrier
\subsection{Generator Quality and Inference Efficiency}
\label{sec:ablations}
\paragraph*{Overall generator quality.} Before deployment, we compared the pretrained LTX-2.5 22B checkpoint (Base) with the post-trained generator evaluated in Section~\ref{sec:quality-cost}. The latter underwent domain SFT, Diffusion-DPO, and online RL (SFT + DPO + RL). Each of the 300 single-shot tasks yielded one matched video pair, which one reviewer judged using the blinded Arena protocol in Section~\ref{sec:arena}. Both checkpoints received the same agent-produced prompt and reference assets for each request and used the same output specification, seed, and sampling settings. Table~\ref{tab:ablation-plan} shows that reviewers preferred the post-trained generator on 201 of the 263 decisive pairs (76.4\%).

\begin{table}[!htb]
\centering\small
\begin{tabularx}{0.96\linewidth}{@{}Yrrrr@{}}
\toprule
Paired comparison & Wins & Ties & Losses & Both unusable \\
\midrule
SFT + DPO + RL vs.\ Base & 201 & 12 & 62 & 25 \\
\bottomrule
\end{tabularx}
\caption{Blinded comparison on 300 matched requests. Outcomes are from the post-trained generator's perspective.}
\label{tab:ablation-plan}
\end{table}

\FloatBarrier
\paragraph*{Stage-wise comparison.} To examine when preferences changed during training, we compared adjacent checkpoints in the Arena on a separate set of 100 tasks. Each task contributed one pair to each comparison (Table~\ref{tab:stage-preferences}). Reviewers preferred the SFT checkpoint to the base generator on 28 tasks and preferred the base on eight. After Diffusion-DPO and online RL, reviewers preferred the post-trained generator to SFT on 31 tasks and preferred SFT on seven. Ties were the most frequent outcome in both comparisons.

\begin{table}[!htb]
\centering\small
\begin{tabularx}{0.96\linewidth}{@{}Yrrrr@{}}
\toprule
Paired comparison & Wins & Ties & Losses & Both unusable \\
\midrule
SFT vs.\ Base & 28 & 43 & 8 & 21 \\
SFT + DPO + RL vs.\ SFT & 31 & 47 & 7 & 15 \\
\bottomrule
\end{tabularx}
\caption{Arena preferences on the same 100 tasks for both stage comparisons. Wins and losses are relative to the first checkpoint in each row.}
\label{tab:stage-preferences}
\end{table}

\begin{figure}[!htbp]
\centering
\includegraphics[width=0.66\linewidth]{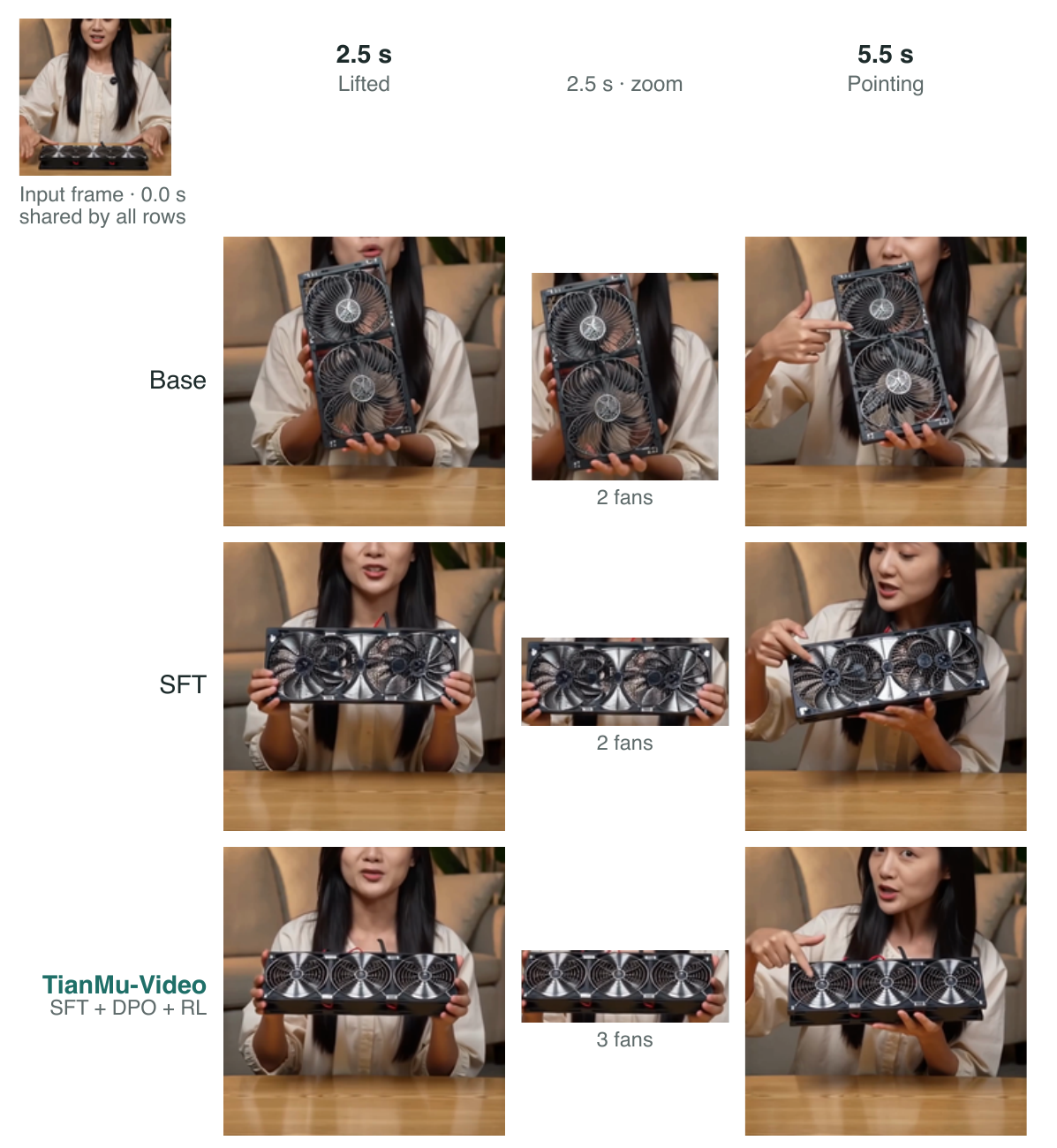}
\caption{Product structure across post-training checkpoints on a three-fan demonstration. All three videos are generated from the same request and conditioning frame (left); rows show the base model, the SFT checkpoint, and TianMu-Video after SFT, DPO, and RL. Frames are sampled at the same timestamps and cropped identically. At 2.5 s the base model replaces the unit with a portrait housing carrying two fans, and SFT keeps the wide housing but enlarges two fans to fill the space of three; TianMu-Video preserves the housing outline and the row of three fans through the pointing shot at 5.5 s.}
\label{fig:checkpoint-showcase}
\end{figure}

\paragraph*{Effect of step distillation.} For PDD, we randomly sampled 100 of the 500 production requests evaluated in Section~\ref{sec:quality-cost}. For each request, reviewers compared the outputs from PDD and undistilled TianMu-Video (Table~\ref{tab:pdd-quality}). They judged the two outputs comparable in product preservation on 91 requests. For task completion, they preferred PDD on 30 requests and the undistilled model on 16. Among videos with a determinate usability judgment, reviewers rated 91.75\% (89/97) of PDD videos and 92.86\% (91/98) of undistilled videos as usable.

\begin{table}[htbp]
\centering\small
\begin{tabularx}{0.96\linewidth}{@{}Yrrrr@{}}
\toprule
Evaluation dimension & PDD better & Tie & PDD worse & Both poor \\
\midrule
Product preservation & 2\% & 91\% & 5\% & 2\% \\
Task completion & 30\% & 50\% & 16\% & 4\% \\
\bottomrule
\end{tabularx}
\caption{PDD versus undistilled TianMu-Video on 100 requests randomly sampled from the 500-request system evaluation. Each row uses all 100 pairs. Both poor means that neither video met the criterion. Overall usability, reported in the text, uses only individual videos with a determinate judgment.}
\label{tab:pdd-quality}
\end{table}

PDD reduced median generation latency across all five output specifications (Table~\ref{tab:pdd-latency}). At $768\times1344$ and 145 frames, main-stage denoising was $1.84\times$ as fast, while complete generation took 15.7\% less time. Table~\ref{tab:tmacc-runtime-performance} reports the stage-level measurements.

\begin{table}[!htb]
\centering\small
\begin{tabularx}{0.96\linewidth}{@{}Yrrrr@{}}
\toprule
Output resolution & Frames & Undistilled (s) & PDD (s) & Latency reduction \\
\midrule
$768\times1344$ & 49 & 4.858 & 3.798 & 21.8\% \\
$768\times1344$ & 97 & 6.347 & 5.249 & 17.3\% \\
$768\times1344$ & 145 & 8.121 & 6.846 & 15.7\% \\
$768\times1344$ & 193 & 10.554 & 8.858 & 16.1\% \\
$1024\times1792$ & 145 & 14.494 & 12.100 & 16.5\% \\
\bottomrule
\end{tabularx}
\caption{Generation latency before and after PDD on a single H200. The undistilled and PDD models use eight and four main-stage denoising steps, respectively, with the same optimized runtime and two refinement steps. Times are medians over the same eight inputs after warmup at each specification (24 fps) and include refinement, decoding, and MP4 encoding.}
\label{tab:pdd-latency}
\end{table}

\FloatBarrier
\subsection{Product-Grounded Video Assessment}
\label{sec:judge-assessment}
\begin{figure}[!htbp]
\centering
\includegraphics[width=\linewidth]{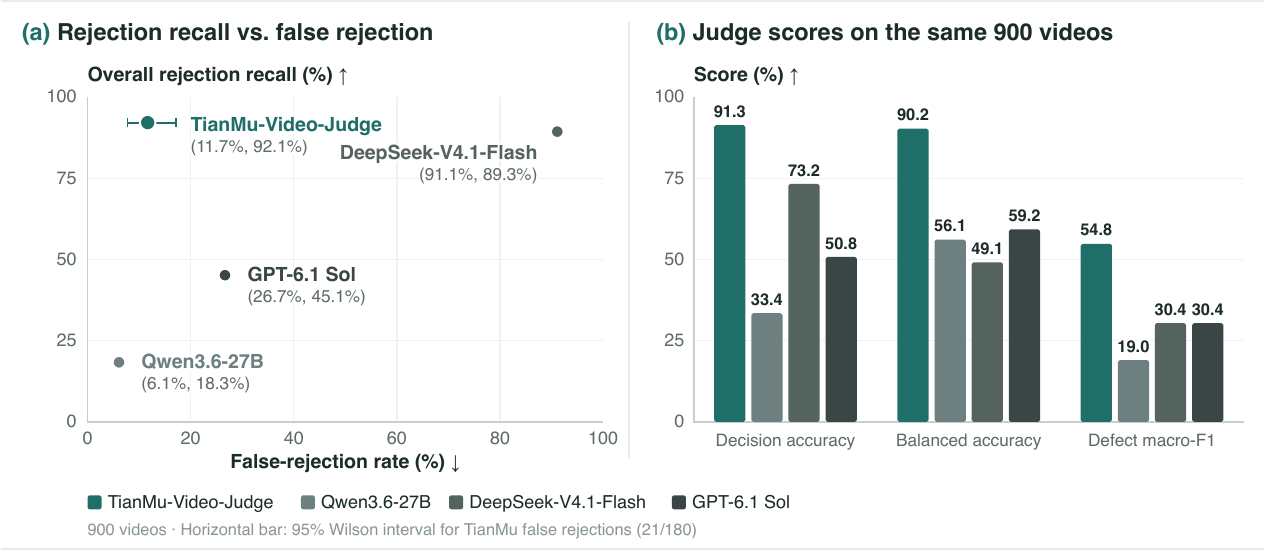}
\caption{Product-grounded screening on 900 videos. (a) Rejection recall versus false-rejection rate. The horizontal bar shows the 95\% Wilson interval for the TianMu-Video-Judge false-rejection rate (21/180). (b) Decision accuracy, balanced accuracy, and defect macro-F1. Balanced accuracy weights rejection recall and specificity equally. Colors identify the same models in both panels.}
\label{fig:judge-assessment}
\end{figure}

We evaluated TianMu-Video-Judge and three baselines on the same test set of 900 videos, each labeled by human reviewers as accepted or rejected (Figure~\ref{fig:judge-assessment}). TianMu-Video-Judge used the screening inputs defined in Section~\ref{sec:adaptive-planning}. It rejected 21 of the 180 videos accepted by reviewers (11.67\%, Table~\ref{tab:judge-accepted-counts}) and had a reported rejection recall of 92.08\%. The Qwen3.6-27B baseline rejected fewer accepted videos (6.11\%) but detected only 18.33\% of rejected videos. DeepSeek-V4.1-Flash detected 89.31\% of rejected videos and also rejected 91.11\% of accepted videos. TianMu-Video-Judge had the highest overall decision accuracy of the four models (91.3\%). Appendix~\ref{app:judge-planner-validation} defines the five screening metrics. Table~\ref{tab:rl-reward-agreement} reports a separate evaluation of the Judge as a training reward, measuring agreement with human preferences on 186 pairs of online RL rollouts.

\FloatBarrier

\subsection{Limitations}
Observed failures include product deformation, logo and text drift, incomplete actions, incorrect hand--product interactions, and temporal or cross-shot discontinuity. When a required action is missing from the final video, the video alone gives limited evidence about the cause. Comparing the brief, the executed request, and the output helps assess whether the omission arose during planning or rendering. Evaluation is limited by reference quality, task and category coverage, reviewer population, model-version changes, and the difficulty of assessing fine product details. Arena preference measures perceived suitability for the specified brief; commercial outcomes require separate deployment studies. Automated diagnostics may also exhibit errors correlated with those of training rewards.
\section{Conclusion}
\label{sec:conclusion}
TianMu-Video links shot planning to generator training through the executed request and its references. Livestream demonstrations and screened synthetic tasks provide supervision for SFT. A reviewed failure identifies both an interval for teacher correction and a condition for fresh rollouts. Human verification supplies the preference pairs for DPO, and a fixed Judge with rule-based checks supplies feedback for online RL. Four-step distillation provides a separate LTX inference configuration.

On the evaluated tasks, TianMu-Video achieved 91.8\% acceptance and Seedance~2.0 achieved 95.0\%. The mean end-to-end cost per 20-second video was approximately 155 times as high for Seedance~2.0 as for TianMu-Video. In a blinded comparison on 300 matched single-shot tasks before deployment, reviewers preferred the final online RL checkpoint over the generator before domain SFT in 76.4\% of decisive pairs. At $768\times1344$ resolution and 145 frames on one H200, four-step distillation reduced median generation latency, including MP4 encoding, from 8.121 to 6.846\,s (15.7\%).
\setlength{\bibsep}{1.5pt}

\clearpage
\appendix
\section{Domain Data and Supervised Training}
\label{app:domain-training}
\subsection{Construction of training examples}
\label{app:data-config}
\paragraph{Livestream demonstrations.}
We screen standardized replay candidates for visible presenters at 0.33 frames/s. Person and face coverage must reach 10\% and 5\%, respectively, with at most 20\% multi-person coverage. Candidates then undergo image and audio screening (median NIQE at most 14 over six frames; reject music coverage above 70\% when a person is visible). Dense person detection at one frame/s and word-level speaker attribution determine which intervals to retain.

A whole clip of up to 30\,s can be reused when at least half of the dense observations show one person and none show multiple people. For local extraction, we select up to two 3--15\,s windows per candidate. A window must have at least 80\% single-person coverage by duration, gaps between words of at most 0.85\,s, and speaker-attribution confidence of at least 0.20. We adjust boundaries using audiovisual correspondence and apply the same cut to video, audio, and word timings. In the cohort in Figure~\ref{fig:data-retention}, 34.14\% of standardized sources contributed a clean window, yielding 26.65\% of the original duration. Each source counts once per stage even when it yields two windows.

\paragraph{Teacher demonstrations.}
We sample requests from the production distribution and give the teacher the same agent-prepared prompt and references as the target generator. Rejection sampling retains candidates that preserve the product and complete the requested action. Each accepted video is paired with its original condition, so the demonstration supervises the request the generator will receive at execution.

\subsection{Domain corpus composition}
\label{app:domain-composition}
\begin{table}[!htbp]\centering\small
\begin{tabularx}{\linewidth}{@{}lY@{}}\toprule
Dimension & Share of training samples (\%) \\ \midrule
Duration & Below 5\,s 24.70, 5 to below 10\,s 42.55, at least 10\,s 32.75.\\
Motion difficulty & Basic 17.50, moderate 72.12, complex 10.37.\\
Action labels & Holding/display 65.44, expressive explanation 58.73, pose change/turning 50.59, gesturing/pointing 50.18, pushing/pulling/lifting/placing 44.11, touching/arranging 37.82, fine manipulation 13.01, putting on/removing clothing 8.55, other 0.68, no person 0.04.\\
\bottomrule\end{tabularx}
\caption{Percentages are computed over the full set of over 3 million training samples retained from livestream replays. Duration and motion difficulty each partition the corpus. The automatically assigned action labels can co-occur. Percentages are rounded independently.}
\label{tab:training-corpus}\end{table}
\FloatBarrier

\clearpage
\subsection{Caption annotation and human validation}
\label{app:captioner-config}
Seed 2.5 Pro proposes ordered action stages and a summary for each seed clip. Reviewers check the objects, actions, and temporal order against the video. A change in orientation, position, or product operation starts a new stage. The protocol targets three to eight stages and permits fewer for clips with little action. The reviewed set comprises approximately 19,000 training, 500 validation, and 500 test examples. We adapt Qwen3.6-35B-A3B for one epoch at a learning rate of $10^{-4}$ with its visual encoder frozen, sampling at a target of 2 fps with a budget of 4--24 frames.

Reviewers compared captions from TianMu-Video-Captioner with those from Qwen3.5-122B and, separately, with those from its teacher, Seed 2.5 Pro. Model identities were hidden in both comparisons. On the 300 clips in the Qwen comparison, reviewers preferred TianMu-Video-Captioner in 78.3\% of cases. Figure~\ref{fig:action-captions} shows how a caption can preserve the action order yet introduce an action absent from the clip.

\subsection{Generator SFT supervision}
\label{app:sft-config}
Both data sources support first-frame-conditioned training. In livestream clips, the ordered action caption specifies the motion observed after the selected first frame. In teacher demonstrations, the agent's executed request supplies the condition and an accepted teacher video supplies the target. The generator keeps the first frame clean and learns from subsequent video frames and aligned audio. Video-side adapters specialize the pretrained backbone while the audio-specific and cross-modal projections remain frozen.

\subsection{Comparison with public video corpora}
\label{app:corpus-comparison}
Table~\ref{tab:public-corpora} compares the unit of supervision in public datasets with that used for TianMu-Video. For a product demonstration, the temporal boundaries determine whether the requested action can be learned from the clip. For example, a person holding a closed container establishes its appearance; an interval that also shows the lid coming off provides a target for the opening action.

\begin{table}[!htbp]\centering\small
\begin{tabularx}{\linewidth}{@{}lYY@{}}\toprule
Corpus & How clips are selected & Supervision available per clip \\ \midrule
OpenVid-1M~\cite{openvid} & Visual-quality, motion, and shot filtering across open-domain video. & Video paired with a detailed scene caption. \\
HOIGen-1M~\cite{tm_hoigen} & Selection of clips showing human--object interaction. & Video with an interaction-focused description. \\
OpenHumanVid~\cite{tm_openhumanvid} & Human-centric clips screened for motion, speech, and audiovisual synchronization. & Human-motion captions, pose information, and speech. \\
TalkVerse~\cite{tm_talkverse} & Single-speaker talking videos filtered for audiovisual alignment. & Talking-person video, speech and pose information, and audiovisual descriptions. \\
TianMu-Video & Speaker-aligned windows from livestreams and accepted teacher outputs for production requests. & Livestream clips pair a first frame and aligned audio/video with ordered product actions. Teacher videos retain the initiating prompt and product references. \\
\bottomrule\end{tabularx}
\caption{Clip construction and supervision in representative video corpora. The two TianMu-Video sources serve the same generation interface while retaining their respective annotations and conditions.}
\label{tab:public-corpora}\end{table}
\FloatBarrier

\clearpage
\section{Distillation and Inference Timing}
\label{app:tmacc-inference}
\subsection{Student training and sampling}
\label{app:tmacc-training}
Both teacher and student start from the official LTX-2.5 22B distilled base and the same domain LoRA checkpoint. The teacher and domain adapter stay frozen while the student updates its video backbone parameters and PDD heads. Training uses 40,000 first-frame/text conditions and 9,900 conditions that also supply real audio. The first frame remains fixed on each student trajectory. The student advances $L=64$ of $N=256$ intervals per evaluation and therefore needs four evaluations for the main stage; spatial refinement follows separately.
\begin{table}[!ht]
\centering
\small
\caption{\textbf{Training and sampling configuration for PDD4 (four steps, 4 NFE).}}
\label{tab:tmacc-distillation-training}
\begin{tabularx}{\linewidth}{@{}l>{\raggedright\arraybackslash}X@{}}
\toprule
Item & Configuration \\
\midrule
Teacher / student initialization & Official LTX-2.5 22B distilled; the same domain LoRA at strength 1.0 \\
Conditioning data & 40,000 image-to-video conditions and 9,900 first-frame- and audio-conditioned video (FA2V) conditions \\
PDD parameters & $N=256$, $L_{\min}=L_{\max}=64$, time shift = 10 \\
Hardware and batch & $8\times$ B200; one trajectory per GPU, global batch eight \\
Optimizer & AdamW; learning rate $3\times10^{-6}$, weight decay zero \\
Training precision & FP32 trainable student parameter storage, BF16 computation \\
Teacher guidance & CFG = 1, STG = 0, modality scale = 1 \\
Training budget & One pass over 49,900 conditions in 6,238 batches. Each batch traverses four blocks with one optimizer update per block ($6{,}238\times4=24{,}952$ updates), taking approximately 17 hours. \\
Final checkpoint & PDD student saved at update 24,952 \\
Four-step noise boundaries & $[1,\,30/31,\,10/11,\,10/13,\,0]$ \\
Stage~1 sampling & 4 steps, 4 NFE; first-frame and text conditions; no extra CFG/STG evaluations \\
\bottomrule
\end{tabularx}
\end{table}
\FloatBarrier
\subsection{Single-GPU profiling and matched measurements}
\label{sec:tmacc-setup}
All configurations use one H200 with BF16 resident weights, batch size one, seed 42, and 24 fps. At each output specification, we run one warmup request before measuring the same eight first-frame/prompt pairs. Stage~1 timing uses CUDA synchronization and covers main-stage denoising. Complete generation also includes refinement, video decoding, and MP4 encoding.

\begin{figure}[!htbp]\centering
\includegraphics[width=.82\linewidth]{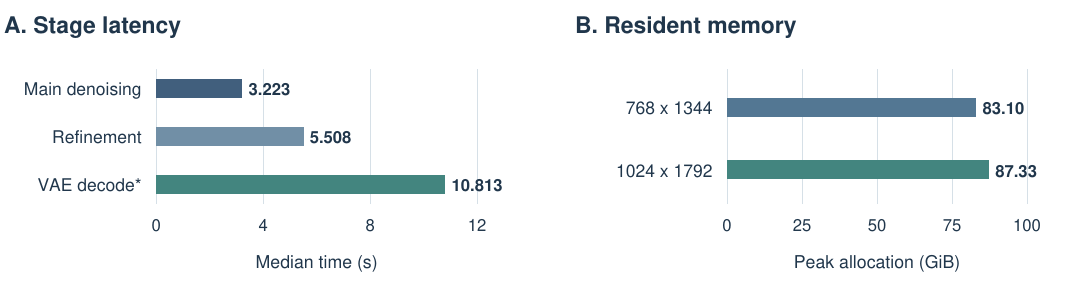}
\caption{Official eight-step baseline on one H200. Left: median component latency at $768\times1344$ and 145 frames. The asterisk marks VAE decoding, timed separately under the eight-step configuration. Complete generation was measured independently, including MP4 encoding (22.207\,s). Right: peak allocated memory, including resident weights, at two resolutions and 145 frames.}
\label{fig:stage-profile}\end{figure}

\paragraph{Where inference time is spent.}
At $768\times1344$ and 145 frames, the official 30-step configuration uses four guidance evaluations per step (120 main-stage NFE). Its median main-stage latency is 43.179\,s, compared with 12.108\,s for VAE decoding and 62.874\,s for complete generation. In the official eight-step configuration, main-stage denoising falls to 3.223\,s. Decoding takes 10.813\,s in a separate component measurement, exceeding either denoising stage (Figure~\ref{fig:stage-profile}). This motivates measuring both denoising and complete generation when assessing PDD.

At fixed resolution ($768\times1344$), extending the clip from 49 to 193 frames increases eight-step decoding time from 3.693 to 14.369\,s. At fixed length (145 frames), increasing the resolution to $1024\times1792$ raises decoding time to 18.206\,s and peak allocation from 83.10 to 87.33\,GiB. These measurements describe the official baseline; the matched eight- and four-step runs below share an optimized decoder.

\FloatBarrier
\paragraph{Matched denoising and complete-generation comparisons.}
The official reference runs eight main-stage evaluations, three refinement evaluations, dense attention, eager execution, and DiffVAE~\cite{tmacc_ltx_official}. The optimized eight- and four-step configurations both use compiled transformer blocks, Sol-Attn in refinement, ConvVAE, and two refinement evaluations~\cite{tmacc_sol_engine2026,tmacc_sol_ltx25,tmacc_sol_attn2026,tmacc_ltx_video_vae}. Comparing these two optimized configurations isolates the change in denoising schedule. Comparing the final configuration with the official reference measures the combined effect of distillation and runtime changes.

\begin{table}[!htbp]\centering\small\setlength{\tabcolsep}{3pt}
\begin{tabular}{@{}l r r r r r r r r@{}}\toprule
 & & \multicolumn{3}{c}{Stage 1 denoising} & \multicolumn{4}{c}{Complete generation incl. encoding}\\
\cmidrule(lr){3-5}\cmidrule(l){6-9}
Resolution & Frames & 8 NFE & 4 NFE & Speedup$^{a}$ & Ref.\ 8+3 & Opt.\ 8+2 & PDD\ 4+2 & Speedup$^{b}$\\
\midrule
$768\times1344$ & 49 & 2.404 & 1.313 & $1.829\times$ & 8.184 & 4.858 & 3.798 & $2.155\times$ \\
$768\times1344$ & 97 & 2.439 & 1.336 & $1.826\times$ & 14.211 & 6.347 & 5.249 & $2.707\times$ \\
$768\times1344$ & 145 & 2.712 & 1.473 & $1.842\times$ & 22.207 & 8.121 & 6.846 & $3.226\times$ \\
$768\times1344$ & 193 & 3.573 & 1.891 & $1.891\times$ & 29.623 & 10.554 & 8.858 & $3.341\times$ \\
$1024\times1792$ & 145 & 4.986 & 2.606 & $1.918\times$ & 40.615 & 14.494 & 12.100 & $3.361\times$ \\
\bottomrule\end{tabular}
\caption{Median latency (seconds) across matched inputs at each output resolution (width $\times$ height). In a schedule $m+r$, $m$ counts main-stage evaluations and $r$ counts refinement evaluations. Speedups are medians of per-input ratios. $^{a}$Eight versus four denoising evaluations under the shared optimized runtime. $^{b}$Official reference versus the integrated PDD pipeline.}
\label{tab:tmacc-runtime-performance}\end{table}
At $768\times1344$ and 145 frames, the matched optimized runs take 8.121 and 6.846\,s for complete generation, a 15.7\% reduction in median latency. The corresponding paired main-stage speedup is $1.842\times$.
\FloatBarrier
\clearpage
\section{Training the Planner and Product-Grounded Judge}
\label{app:judge-planner-models}
\subsection{Multi-task supervision for the planning VLM}
\label{app:judge-planner-planner}
The planner shares parameters across seven tasks, each with its own instruction and output format. Asset selection returns references to source images. Multi-image planning associates those references with shot content and motion. Prompt enhancement turns a chosen image and shot intention into camera or subject motion instructions, specifying which product markings and scene elements must persist. Reference-guided image assessment compares the prepared image with its product source before video generation.

Two filtering rounds retained 203,492 of 221,058 production examples (92.1\%). They checked response structure, repetition, omissions, and instruction constraints, repairing recoverable formatting errors. Table~\ref{tab:judge-planner-planner-data} groups the retained examples by the output of the supervised task. Motion-prompt enhancement contributes to content generation because its target is the text sent to the generator. Multi-image shot planning contributes to agent planning because its target assigns references and motion intentions to shots.

\begin{table}[!htbp]\centering\small
\begin{tabularx}{\linewidth}{@{}l r Y@{}}\toprule
Capability & Examples & Supervised tasks \\ \midrule
Agent Plan & 45,503 & Multi-image shot planning. \\
Content Generation & 142,390 & Spoken content, motion-prompt enhancement, and presentation text (subtitle keywords, titles, and tags). \\
Asset Understanding & 15,599 & Product asset selection, visible-attribute interpretation, and reference-guided image assessment. \\
\midrule
Total & 203,492 & Each example contributes to one group. \\
\bottomrule\end{tabularx}
\caption{Planning VLM supervision grouped by capability.}
\label{tab:judge-planner-planner-data}\end{table}
\FloatBarrier
\subsection{Human supervision and error-driven Judge alignment}
\label{app:judge-planner-judge}
The Judge uses the inputs defined in Section~\ref{sec:adaptive-planning}. It predicts a Boolean \texttt{pass} field and, for a rejection, one principal defect category: product authenticity, dynamic consistency, visual composition, content expression, or safety compliance. Accepted videos carry a null category.

\paragraph{Supervised initialization.}
We fine-tune Qwen3.6-27B on 500,000 human-reviewed examples (220,000 accepted and 280,000 rejected). We deduplicate by product identity and normalized video filename and use the latest valid decision. Video identities in the fixed regression set are excluded before both supervised training and hard-example selection.

\clearpage
\paragraph{Selection for alignment.}
The supervised Judge screens a pool of 100,000 human-labelled candidates. We use its predictions to select missed defects, category errors, false rejections, and correctly judged anchors (Table~\ref{tab:judge-planner-hard-pool}). Each group draws 60\% of its examples from refreshed feedback and 40\% from archived feedback, with at most two examples per product. Human decisions and categories supply the targets.
\begin{table}[!htbp]
\centering\small
\renewcommand{\arraystretch}{1.15}
\begin{tabularx}{\linewidth}{@{}>{\raggedright\arraybackslash}p{0.23\linewidth}rY@{}}
\toprule
Selection bucket & Examples & Alignment role \\
\midrule
Missed defects & 9,000 & Improve detection of human-rejected candidates \\
Incorrect principal category & 5,000 & Refine category boundaries on rejected candidates \\
False rejections & 3,000 & Preserve the acceptance boundary for usable material \\
Correct anchors & 3,000 & Retain established decisions and category assignments \\
\midrule
Total & 20,000 & Human labels provide all optimization targets \\
\bottomrule
\end{tabularx}
\caption{Error-driven alignment set for the refreshed-feedback configuration. Model predictions determine selection; human decisions and categories determine rewards.}
\label{tab:judge-planner-hard-pool}
\end{table}
\paragraph{Decision rewards and optimization.}
During GRPO, the Judge samples four candidate decisions for each input. The reward penalizes a missed defect more heavily than a false rejection and gives additional credit for identifying the correct principal category (Table~\ref{tab:judge-planner-judge-rewards}). Both training stages use rank-8 LoRA with scaling 32, BF16, and sampling at 2 fps up to 20 frames. The learning rates are $10^{-4}$ for SFT and $5\times10^{-7}$ for GRPO, with a KL coefficient of 0.04 and a budget of up to 1,000 GRPO steps.
\begin{table}[!htbp]
\centering\small
\renewcommand{\arraystretch}{1.12}
\begin{tabularx}{\linewidth}{@{}lY@{}}\toprule
Candidate outcome & Treatment in Judge alignment \\ \midrule
Invalid response & Penalize malformed output or an invalid combination of decision and category. \\
Missed defect & Penalize accepting a human-rejected video more heavily than rejecting a usable video. \\
False rejection & Penalize rejecting a video accepted by reviewers. \\
Correct acceptance & Reward passing a usable video with a null rejection category. \\
Correct rejection & Reward rejecting a defective video; give additional credit when the predicted principal category matches the human label. \\
\bottomrule\end{tabularx}
\caption{Qualitative decision-reward rules for training the Judge on human feedback.}
\label{tab:judge-planner-judge-rewards}
\end{table}
\FloatBarrier
\subsection{Judge evaluation units and metric definitions}
\label{app:judge-planner-validation}
In Figure~\ref{fig:judge-assessment}, decision accuracy measures agreement with human labels across 900 videos. Rejection recall and specificity measure agreement on human-rejected and human-accepted videos, respectively. Their mean is balanced accuracy. Defect macro-F1 averages the five category F1 scores on human-rejected videos.

\begin{table}[!htb]
\centering\small
\begin{tabular}{@{}lrrrr@{}}
\toprule
Human label & Accepted by Judge & Rejected by Judge & Total & False-rejection rate \\
\midrule
Accepted & 159 & 21 & 180 & 11.67\% \\
\bottomrule
\end{tabular}
\caption{TianMu-Video-Judge on human-accepted videos. The 95\% Wilson score interval for the false-rejection rate is 7.76--17.18\%. Specificity is 88.33\%, giving 90.2\% balanced accuracy with the reported 92.08\% rejection recall.}
\label{tab:judge-accepted-counts}
\end{table}

Table~\ref{tab:rl-reward-agreement} instead measures agreement with human preferences on 186 randomly sampled rollout pairs, ranked by the predicted probability of \texttt{true} in the Judge's \texttt{pass} field.
\clearpage
\section{Human Evaluation Protocol}
\label{app:arena-criteria}
\paragraph{Paired comparisons in the Arena.}
Reviewers see the production brief, product references, and two anonymously presented videos, with randomized left--right placement. They choose the preferred output for the specified criterion, record a tie for two comparable usable outputs, or mark both unusable. For the final-checkpoint comparison, the two generators receive the same executed request, references, seed, and sampling settings. The decisive win rate divides wins by wins plus losses. Section~\ref{sec:ablations} reports all four counts for the 300 pairs. The same interface can compare different models on a specified capability.

\paragraph{Complete-request usability.}
Each of the five systems receives the same 500 production briefs. Reviewers compare one final delivery per system and request against the product information, reference assets, and requested demonstration, then assign a usable/unusable label. For a rejected delivery they can record the defect type, severity, and a short description. The system acceptance rate divides the number of usable videos by 500 (Section~\ref{sec:quality-cost}). A convincing shot of the right product can still fail when the brief requires a visible action, such as pouring, and the delivery omits it.

\begin{table}[!htbp]\centering\small
\begin{tabularx}{\linewidth}{@{}lY@{}}\toprule
Video criterion & Evidence in the delivered video\\ \midrule
Instruction following & The requested actions reach their specified end states; shots, visible text, and speech convey the required content.\\
Product fidelity & Shape, proportions, logos, color, and material agree with the product references across frames and views.\\
Motion quality & Human--product interactions are plausible; objects and states persist across shots; visible speech and actions align with the audio where applicable.\\
Visual quality & The product and its relevant details remain visible during motion; composition and image quality support inspection.\\
Audio quality & Generated speech is intelligible, and effects and mixing suit the scene.\\
\bottomrule\end{tabularx}
\caption{Observable evidence for human video review. Reviewers apply the criteria supported by the conditioning mode and requested by the brief.}
\label{tab:video-rubric}\end{table}

\paragraph{Conditioning-specific criteria.}
For supplied audio and image (AI2V), assess image adherence and synchronization with the supplied speech; audio-quality scoring applies only to generated audio. For first/last-frame conditioning (FL2VA), assess adherence at both endpoints and the plausibility of the transition. For reference-conditioned audiovisual generation (Ref2VA), assess the product against the supplied references and evaluate the requested action and generated audio.
\FloatBarrier

\section*{Team Members}
Qi Wang, Hairui Peng, Junhan Liu, Mengze Wei, Libin Ma, Baokun Pan, Xing Gao


\begin{thebibliography}{99}
\small
\bibitem{vdnh3} H. Xi et al. \emph{VideoDeltaNet on MiniMax H3}. Official project and training/inference code, 2026. \url{https://github.com/OpenVDN/vdn-minimax-h3}.
\bibitem{hunyuan} W. Kong et al. \emph{HunyuanVideo: A Systematic Framework For Large Video Generative Models}. arXiv:2412.03603, 2024. \url{https://arxiv.org/abs/2412.03603}.
\bibitem{wan} Team Wan et al. \emph{Wan: Open and Advanced Large-Scale Video Generative Models}. arXiv:2503.20314, 2025. \url{https://arxiv.org/abs/2503.20314}.
\bibitem{ltx} Y. HaCohen et al. \emph{LTX-Video: Realtime Video Latent Diffusion}. arXiv:2501.00103, first submitted December 2024. \url{https://arxiv.org/abs/2501.00103}.
\bibitem{evbench} H. Chen, J. Zheng, K. Liu, X. Liu, L. Qu, M. Li, W. Liu, and C. Yan. \emph{EVBench: A Comprehensive Benchmark of Video Generative Models for E-commerce Scenarios}. ACM Transactions on Multimedia Computing, Communications, and Applications, 22(10), pp. 1--23, 2026. \url{https://doi.org/10.1145/3830242}. \url{https://rkid8.github.io/EVBench-project/}.
\bibitem{adspark} Z. Yang et al. \emph{AdSpark: A Large-Scale Dataset and Benchmark for Product-Centric Advertisement Video Generation}. arXiv:2610.10047, 2026. \url{https://arxiv.org/abs/2610.10047}.
\bibitem{codirector} Y. Song et al. \emph{Co-Director: Agentic Generative Video Storytelling}. arXiv:2604.24842, 2026. \url{https://arxiv.org/abs/2604.24842}.
\bibitem{genadbench} Y. Song et al. \emph{GenAD-Bench}. Dataset hub accompanying Co-Director, 2026. \url{https://co-director-agent.github.io/genad_bench.html}.
\bibitem{boreal} Creatify Research Team. \emph{Introducing Boreal-H3: The Next Frontier in Video Is Post-Training}. Industrial technical blog, September 28, 2026. \url{https://labs.creatify.ai/research/boreal-h3-technical-report}.
\bibitem{videodirector} H. Lin, A. Zala, J. Cho, and M. Bansal. \emph{VideoDirectorGPT: Consistent Multi-Scene Video Generation via LLM-Guided Planning}. COLM, 2024. \url{https://arxiv.org/abs/2309.15091}.
\bibitem{videostudio} F. Long, Z. Qiu, T. Yao, and T. Mei. \emph{VideoStudio: Generating Consistent-Content and Multi-Scene Videos}. ECCV, 2024. \url{https://vidstudio.github.io/}.
\bibitem{spagent} R.-C. Tu et al. \emph{SPAgent: Adaptive Task Decomposition and Model Selection for General Video Generation and Editing}. arXiv:2411.18983, 2024. \url{https://arxiv.org/abs/2411.18983}.
\bibitem{videoagent} A. Soni et al. \emph{VideoAgent: Self-Improving Video Generation for Embodied Planning}. arXiv:2410.10076, version 3, 2025. \url{https://arxiv.org/html/2410.10076v3}.
\bibitem{vista} Xuan Long Do et al. \emph{VISTA: A Test-Time Self-Improving Video Generation Agent}. CVPR, 2026. Official publication page: \url{https://research.google/pubs/vista-towards-test-time-self-improving-video-generation-agent/}.
\bibitem{mvagent} X. Kong et al. \emph{MVAgent: Multi-Agent Video Generation via Consistent Condition Construction and Shot-Level Policy Optimization}. arXiv:2609.30609, 2026. \url{https://arxiv.org/abs/2609.30609}.
\bibitem{tempact} J. Wang et al. \emph{TempAct: Advancing Temporal Plausibility in Autoregressive Video Generation via Planner-Executor RL}. arXiv:2606.28016, 2026. \url{https://arxiv.org/abs/2606.28016}.
\bibitem{progressive} T. Salimans and J. Ho. \emph{Progressive Distillation for Fast Sampling of Diffusion Models}. ICLR, 2022. \url{https://arxiv.org/abs/2202.00512}.
\bibitem{dmd2} T. Yin et al. \emph{Improved Distribution Matching Distillation for Fast Image Synthesis}. NeurIPS, 2024. \url{https://arxiv.org/abs/2405.14867}.
\bibitem{rcm} K. Zheng et al. \emph{Large Scale Diffusion Distillation via Score-Regularized Continuous-Time Consistency}. ICLR, 2026. \url{https://arxiv.org/abs/2510.08431}.
\bibitem{vbench} Z. Huang et al. \emph{VBench: Comprehensive Benchmark Suite for Video Generative Models}. CVPR, 2024. \url{https://arxiv.org/abs/2311.17982}.
\bibitem{vbenchpp} Z. Huang et al. \emph{VBench++: Comprehensive and Versatile Benchmark Suite for Video Generative Models}. arXiv:2411.13503, 2024. \url{https://arxiv.org/abs/2411.13503}.
\bibitem{evalcrafter} Y. Liu et al. \emph{EvalCrafter: Benchmarking and Evaluating Large Video Generation Models}. CVPR, 2024. \url{https://evalcrafter.github.io/}.
\bibitem{panda} T.-S. Chen et al. \emph{Panda-70M: Captioning 70M Videos with Multiple Cross-Modality Teachers}. CVPR, 2024. \url{https://arxiv.org/abs/2402.19479}.
\bibitem{openvid} K. Nan et al. \emph{OpenVid-1M: A Large-Scale High-Quality Dataset for Text-to-video Generation}. ICLR, 2025. \url{https://arxiv.org/abs/2407.02371}.
\bibitem{dancegrpo} Z. Xue et al. \emph{DanceGRPO: Unleashing GRPO on Visual Generation}. arXiv:2505.07818, 2025. \url{https://arxiv.org/abs/2505.07818}.
\bibitem{flowgrpo} J. Liu et al. \emph{Flow-GRPO: Training Flow Matching Models via Online RL}. arXiv:2505.05470, 2025. \url{https://arxiv.org/abs/2505.05470}.
\bibitem{videoscore} X. He et al. \emph{VideoScore: Building Automatic Metrics to Simulate Fine-grained Human Feedback for Video Generation}. EMNLP, 2024. \url{https://aclanthology.org/2024.emnlp-main.127/}.
\bibitem{evads} X. Liu et al. \emph{E-VAds: An E-commerce Short Videos Understanding Benchmark for MLLMs}. ICML, 2026. \url{https://arxiv.org/abs/2602.08355}.
\bibitem{vabench} Creatify. \emph{VABench---VideoAdAgent Bench}. Official repository and benchmark description, accessed October 26, 2026. \url{https://github.com/creatify-ai/VABench}.
\bibitem{remotion} Remotion. \emph{Agent Skills}. Official documentation, accessed October 26, 2026. \url{https://www.remotion.dev/docs/ai/skills}.
\bibitem{higgsfield} Higgsfield. \emph{Higgsfield Skills for Any AI}. Official documentation, accessed October 26, 2026. \url{https://higgsfield.ai/skills}.
\bibitem{creatify} Creatify. \emph{Ad Agent}. Official help documentation, accessed October 26, 2026. \url{https://help.creatify.ai/en/articles/17323796-ad-agent}.

\bibitem{h3} MiniMax. \emph{Open General Intelligence: MiniMax H3 Is Now Open Source}. Official model release, August 3, 2026. \url{https://www.minimax.io/news/minimax-h3-open-source}.
\bibitem{kling} Kling AI. \emph{Kling VIDEO 3.0 Model User Guide}. Official capability documentation, accessed November 1, 2026. \url{https://kling.ai/quickstart/klingai-video-3-model-user-guide}.
\bibitem{seedance2} Team Seedance et al. \emph{Seedance 2.0: Advancing Video Generation for World Complexity}. arXiv:2604.14148, 2026. \url{https://arxiv.org/abs/2604.14148}.
\bibitem{seedance25} ByteDance Seed. \emph{One-take Creation, Flexible Referencing: Introducing Seedance 2.5}. Official release, July 31, 2026. \url{https://seed.bytedance.com/en/blog/one-take-creation-flexible-referencing-introducing-seedance-2-5}.
\bibitem{happyhorse} Alibaba Cloud. \emph{Video Generation and Editing: HappyHorse Model Specifications}. Model Studio documentation, accessed November 1, 2026. \url{https://www.alibabacloud.com/help/en/model-studio/video-generate-edit-model}.
\bibitem{dreambooth} N. Ruiz et al. \emph{DreamBooth: Fine Tuning Text-to-Image Diffusion Models for Subject-Driven Generation}. CVPR, 2023. \url{https://arxiv.org/abs/2208.12242}.
\bibitem{ipadapter} H. Ye et al. \emph{IP-Adapter: Text Compatible Image Prompt Adapter for Text-to-Image Diffusion Models}. arXiv:2308.06721, 2023. \url{https://arxiv.org/abs/2308.06721}.
\bibitem{qwenimage} C. Wu et al. \emph{Qwen-Image Technical Report}. arXiv:2508.02324, 2025. \url{https://arxiv.org/abs/2508.02324}.
\bibitem{seedream4} Team Seedream et al. \emph{Seedream 4.0: Toward Next-generation Multimodal Image Generation}. arXiv:2509.20427, 2025. \url{https://arxiv.org/abs/2509.20427}.
\bibitem{kontext} Black Forest Labs et al. \emph{FLUX.1 Kontext: Flow Matching for In-Context Image Generation and Editing in Latent Space}. arXiv:2506.15742, 2025. \url{https://arxiv.org/abs/2506.15742}.
\bibitem{flux2} Black Forest Labs. \emph{FLUX.2: Image Generation and Editing}. Official product description, accessed November 1, 2026. \url{https://bfl.ai/models/flux-2}.
\bibitem{seedream5} ByteDance Seed. \emph{Seedream 5.0 Pro}. Official product description, accessed November 1, 2026. \url{https://seed.bytedance.com/en/seedream5_0_pro}.
\bibitem{geminiimage} Google. \emph{Gemini 3 Developer Guide: Image Generation}. Official documentation, accessed November 1, 2026. \url{https://ai.google.dev/gemini-api/docs/gemini-3}.
\bibitem{gptimage} OpenAI. \emph{Image Generation}. Official API documentation, accessed November 1, 2026. \url{https://developers.openai.com/api/docs/guides/image-generation}.
\bibitem{opensora} Open-Sora Contributors. \emph{Open-Sora: Training and Fine-tuning Documentation}. Official repository documentation, accessed November 1, 2026. \url{https://github.com/hpcaitech/Open-Sora/blob/main/docs/train.md}.
\bibitem{ltx23} Lightricks. \emph{LTX-2.3 Video Engine}. Official model description, accessed November 1, 2026. \url{https://ltx.io/model/ltx-2-3}.
\bibitem{ltx25} Lightricks. \emph{LTX-2.5}. Official model documentation, accessed November 1, 2026. \url{https://docs.ltx.io/models/ltx-2-5}.
\bibitem{kling4} Kling AI. \emph{Meet Kling 4.0: Create 30s Cinematic Videos}. Official model announcement and rollout description, accessed November 1, 2026. \url{https://kling.ai/feature/kling-4-ai-video-generation}.
\bibitem{vipo} M. Li, J. Wu, J. Cui, X. Li, R. Wang, and C. Chen. \emph{ViPO: Visual Preference Optimization at Scale}. ICLR, 2026. \url{https://openreview.net/forum?id=x5zP3k64Nl}.
\bibitem{rewarddance} J. Wu et al. \emph{RewardDance: Reward Scaling in Visual Generation}. ByteDance Seed technical report, arXiv:2509.08826, 2025. \url{https://arxiv.org/abs/2509.08826}.
\bibitem{diffusiondpo} B. Wallace et al. \emph{Diffusion Model Alignment Using Direct Preference Optimization}. CVPR, 2024. \url{https://openaccess.thecvf.com/content/CVPR2024/html/Wallace_Diffusion_Model_Alignment_Using_Direct_Preference_Optimization_CVPR_2024_paper.html}.
\bibitem{diffusionnft} K. Zheng et al. \emph{DiffusionNFT: Online Diffusion Reinforcement with Forward Process}. ICLR, 2026. \url{https://research.nvidia.com/labs/dir/DiffusionNFT}.
\bibitem{pdd} N. Shaul, C. Liu, A. Vahdat, and J. Berner. \emph{Parallel Decoding Distillation for Fast Image and Video Generation}. arXiv:2607.26004, 2026. \url{https://arxiv.org/abs/2607.26004}.
\bibitem{h3light} ModelTC / LightX2V. \emph{MiniMax-H3 Turbo}. Official repository and model specifications, accessed November 2, 2026. \url{https://github.com/ModelTC/Minimax-H3-Turbo}.
\bibitem{h3larry} larryvrh. \emph{MiniMax-H3 Turbo LoRA}. Community model card, accessed November 2, 2026. \url{https://huggingface.co/larryvrh/MiniMax-H3-Turbo-Lora}.
\bibitem{h3pai} Alibaba PAI. \emph{MiniMax-H3-Acc-LoRAs}. PDD-based acceleration model card, accessed November 2, 2026. \url{https://huggingface.co/alibaba-pai/MiniMax-H3-Acc-LoRAs}.
\bibitem{ptd} PTD Authors. \emph{Parametric Trajectory Distillation}. Official project and inference release, accessed November 2, 2026. \url{https://alan-lanfeng.github.io/PTD/}.
\bibitem{dmad} DMAD Contributors. \emph{DMAD: Distribution Matching as Adversarial Distillation for Fast Visual Generation}. Official training and inference repository, accessed November 2, 2026. \url{https://github.com/Yzmblog/DMAD}.
\bibitem{fasth3} FastVideo. \emph{FastH3 8-Step V2}. Official model card, accessed November 2, 2026. \url{https://huggingface.co/FastVideo/FastVideo-FastH3-8-Step-V2}.
\bibitem{miradata} X. Ju et al. \emph{MiraData: A Large-Scale Video Dataset with Long Durations and Structured Captions}. NeurIPS Datasets and Benchmarks, 2024. \url{https://github.com/mira-space/MiraData}.
\bibitem{videoufo} W. Wang and Y. Yang. \emph{VideoUFO: A Million-Scale User-Focused Dataset for Text-to-Video Generation}. NeurIPS Datasets and Benchmarks, 2025. \url{https://huggingface.co/datasets/WenhaoWang/VideoUFO}.
\bibitem{spatialvid} J. Wang et al. \emph{SpatialVID: A Large-Scale Video Dataset with Spatial Annotations}. CVPR, 2026. \url{https://openaccess.thecvf.com/content/CVPR2026/html/Wang_SpatialVID_A_Large-Scale_Video_Dataset_with_Spatial_Annotations_CVPR_2026_paper.html}.
\bibitem{opens2v} S. Yuan et al. \emph{OpenS2V-Nexus: A Detailed Benchmark and Million-Scale Dataset for Subject-to-Video Generation}. NeurIPS Datasets and Benchmarks, 2025. \url{https://papers.neurips.cc/paper_files/paper/2025/hash/dae77d03bd51a5acfe8519848a3af6c9-Abstract-Datasets_and_Benchmarks_Track.html}.
\bibitem{vbench2} D. Zheng et al. \emph{VBench-2.0: Advancing Video Generation Benchmark Suite for Intrinsic Faithfulness}. arXiv:2503.21755, 2025. \url{https://arxiv.org/abs/2503.21755}.
\bibitem{compbench} K. Sun et al. \emph{T2V-CompBench: A Comprehensive Benchmark for Compositional Text-to-video Generation}. arXiv:2407.14505, 2024. \url{https://arxiv.org/abs/2407.14505}.
\bibitem{videophy2} VideoPhy-2 Authors. \emph{VideoPhy-2: A Challenging Action-Centric Physical Commonsense Evaluation in Video Generation}. ICLR, 2026. \url{https://videophy2.github.io/}.
\bibitem{videoscore2} X. He et al. \emph{VideoScore2: Think before You Score in Generative Video Evaluation}. arXiv:2509.22799, 2025. \url{https://arxiv.org/abs/2509.22799}.
\bibitem{videogenreward} J. Liu et al. \emph{Improving Video Generation with Human Feedback}. NeurIPS, 2025. Accompanying VideoGen-RewardBench. \url{https://huggingface.co/datasets/KlingTeam/VideoGen-RewardBench}.
\bibitem{avbench} D. Hua et al. \emph{VABench: A Comprehensive Benchmark for Audio-Video Generation}. arXiv:2512.09299, 2025; revised 2026. \url{https://arxiv.org/abs/2512.09299}.

\bibitem{ltx_flexible_training} Lightricks. \emph{Flexible Training Strategy}. LTX-2 official source, revision 2362161611a61154d342e02724fb8fe58efd455d. Accessed November 5, 2026. \url{https://github.com/Lightricks/LTX-2/blob/2362161611a61154d342e02724fb8fe58efd455d/packages/ltx-trainer/src/ltx_trainer/training_strategies/flexible.py}.

\bibitem{tm_hoigen} K. Liu et al. \emph{HOIGen-1M: A Large-scale Dataset for Human-Object Interaction Video Generation}. arXiv:2503.23715, 2025. \url{https://arxiv.org/abs/2503.23715}.
\bibitem{tm_openhumanvid} H. Li et al. \emph{OpenHumanVid: A Large-Scale High-Quality Dataset for Enhancing Human-Centric Video Generation}. arXiv:2412.00115, 2025. \url{https://arxiv.org/abs/2412.00115}.
\bibitem{tm_talkverse} Z. Wang et al. \emph{TalkVerse: Democratizing Minute-Long Audio-Driven Video Generation}. arXiv:2512.14938, 2025. \url{https://arxiv.org/abs/2512.14938}.
\bibitem{tmacc_ltx_official} Lightricks. \emph{LTX-2: Two-stage image-to-video pipeline}. Official source code, pinned revision. Accessed November 2, 2026. \url{https://github.com/Lightricks/LTX-2/blob/400fd31054597515f47125691032c04b1c3ee24e/packages/ltx-pipelines/src/ltx_pipelines/ti2vid_two_stages.py}.
\bibitem{tmacc_sol_engine2026} Y. Li, J. Chen, H. Li, H. Liu, J. Yu, L. Zhu, P. Luo, S. Han, and E. Xie. \emph{Sol Video Inference Engine: Agent-Native Full-Stack Acceleration Framework for Efficient Video Generation}. arXiv:2606.23743, 2026. \url{https://arxiv.org/abs/2606.23743}.
\bibitem{tmacc_sol_attn2026} H. Li, Y. Li, J. Chen, T. Ye, H. Liu, J. Yu, D. Wang, R. Zhang, Z. Xie, E. Xie, and S. Han. \emph{Sol-Attn: Accelerating Video Generation Inference via On-the-Fly Attention Sparsification}. arXiv:2607.24027, 2026. \url{https://arxiv.org/abs/2607.24027}.
\bibitem{tmacc_sol_ltx25} NVIDIA SANA Team. \emph{Accelerating LTX-2.5 with the Sol Video Inference Engine}. Official project documentation, August 13, 2026. Accessed November 5, 2026. \url{https://nvlabs.github.io/Sana/Sol-Engine/LTX25/}.
\bibitem{tmacc_ltx_video_vae} Lightricks. \emph{LTX-2: Video VAE Implementation}. Official source code, pinned revision. Accessed November 5, 2026. \url{https://github.com/Lightricks/LTX-2/blob/400fd31054597515f47125691032c04b1c3ee24e/packages/ltx-core/src/ltx_core/model/video_vae/video_vae.py}.

\bibitem{wan26} Alibaba Cloud. \emph{Wan video generation and editing models}. Model Studio API documentation. \url{https://help.aliyun.com/zh/model-studio/video-generate-edit-model}.

\bibitem{anchorcrafter} Z. Xu et al. \emph{AnchorCrafter: Animate Cyber-Anchors Selling Your Products via Human-Object Interacting Video Generation}. arXiv:2411.17383, 2024; revised 2025. \url{https://arxiv.org/abs/2411.17383}.
\bibitem{dreamactorh1} L. Wang et al. \emph{DreamActor-H1: High-Fidelity Human-Product Demonstration Video Generation via Motion-designed Diffusion Transformers}. arXiv:2506.10568, 2025. \url{https://arxiv.org/abs/2506.10568}.
\bibitem{homa} Z. Huang et al. \emph{HunyuanVideo-HOMA: Generic Human-Object Interaction in Multimodal Driven Human Animation}. arXiv:2506.08797, 2025; revised 2026. \url{https://arxiv.org/abs/2506.08797}.

\bibitem{aavideo} Artificial Analysis. \emph{Video Arena: AA-Video-T2V v2.1 and AA-Video-I2V v2.1 Leaderboards}. Human-preference rankings with audio, snapshot November 1, 2026. \url{https://artificialanalysis.ai/video/leaderboard/text-to-video}. \url{https://artificialanalysis.ai/video/leaderboard/image-to-video}.

\end{thebibliography}
\end{document}